\documentclass[10pt,twocolumn,letterpaper]{article}
\PassOptionsToPackage{table}{xcolor}
\usepackage[pagenumbers]{cvpr}
\usepackage{graphicx,caption,pifont}
\usepackage{algorithm,algpseudocode}
\usepackage{amsmath,amssymb,booktabs,array}
\definecolor{DiCaSky}{HTML}{E8F4FC}
\definecolor{DiCaHead}{HTML}{D7EAF8}
\definecolor{DiCaInk}{HTML}{285A7A}
\definecolor{cvprblue}{rgb}{0.21,0.49,0.74}
\usepackage[breaklinks,colorlinks,allcolors=cvprblue]{hyperref}
\hypersetup{pdftitle={DiCa: Displacement-Guided Caching for Multimodal Flow Editing},pdfauthor={Yubo Dong, Xu Jingran, Liang Zhang, Linjian Mo, Hehe Fan}}
\title{DiCa: Displacement-Guided Caching for Multimodal Flow Editing}
\author{Yubo Dong$^{1}$ \quad Xu Jingran$^{2}$ \quad Liang Zhang$^{2}$ \quad Linjian Mo$^{2}$ \quad Hehe Fan$^{1}$\\[3pt]
$^{1}$Zhejiang University \qquad $^{2}$Ant Group}
\begin{document}

\twocolumn[{%
\renewcommand\twocolumn[1][]{#1}%
\maketitle
\begin{center}
    \vspace{-5mm}
    \includegraphics[width=\textwidth]{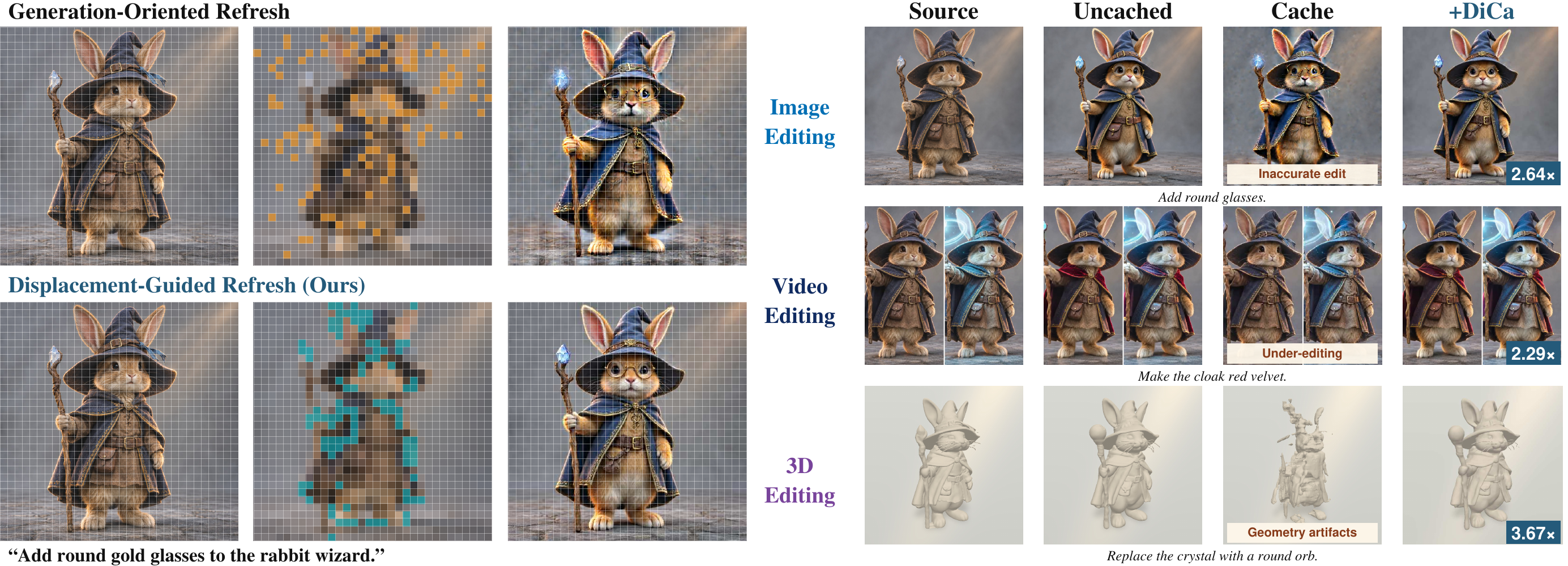}
    \vspace{-3mm}
    \captionsetup{hypcap=false}\captionof{figure}{\textbf{DiCa: Displacement-Guided Cache
Refresh for Multimodal Flow Editing.}
(Left) Compared with generation-oriented refresh, DiCa selects
tokens using source--target displacement accumulated since
the latest full refresh. The cartoon-editing example shows
the resulting differences in refresh locations.
(Right) Qualitative comparisons across image, video, and native
3D editing illustrate how DiCa preserves details and
structures closer to uncached (Dense) outputs.
}

    \label{fig:teaser}
    \vspace{0mm}
\end{center}%
}]
\begin{abstract}\fontsize{9.7pt}{11.2pt}\selectfont
Training-free flow editing modifies images, videos, and 3D assets from human instructions without model finetuning. Despite its flexibility, simultaneously evaluating coupled source and target trajectories requires substantial computational overhead. While generation-oriented refresh methods do not explicitly account for the relative evolution of these trajectories, we introduce \textbf{DiCa} (\textbf{Di}splacement-Guided \textbf{Ca}ching), which is built upon the principle of relative displacement anchoring. Specifically, \textbf{DiCa} prioritizes tokens by their net editing-state displacement since the most recent full refresh. At partial-refresh steps, sharing top-$K$ displacement indices across branches concentrates computation on actively edited regions and minimizes the residual displacement energy of unrefreshed tokens. Moreover, \textbf{DiCa} requires no attention-map extraction, integrating into diverse caching hosts with low extra overhead. Experiments across image, video, and 3D editing benchmarks show that \textbf{DiCa} consistently reduces latent and perceptual errors from uncached outputs when integrated with ToCa, DuCa, RAS and BiGain, and transfers to other flow editing methods.\\
\href{https://cnsdqd-dyb.github.io/workshare/dica/}{\textnormal{Project page: cnsdqd-dyb.github.io/workshare/dica/}}\par
\end{abstract}

\begin{figure*}
    \centering
    \includegraphics[width=\linewidth]{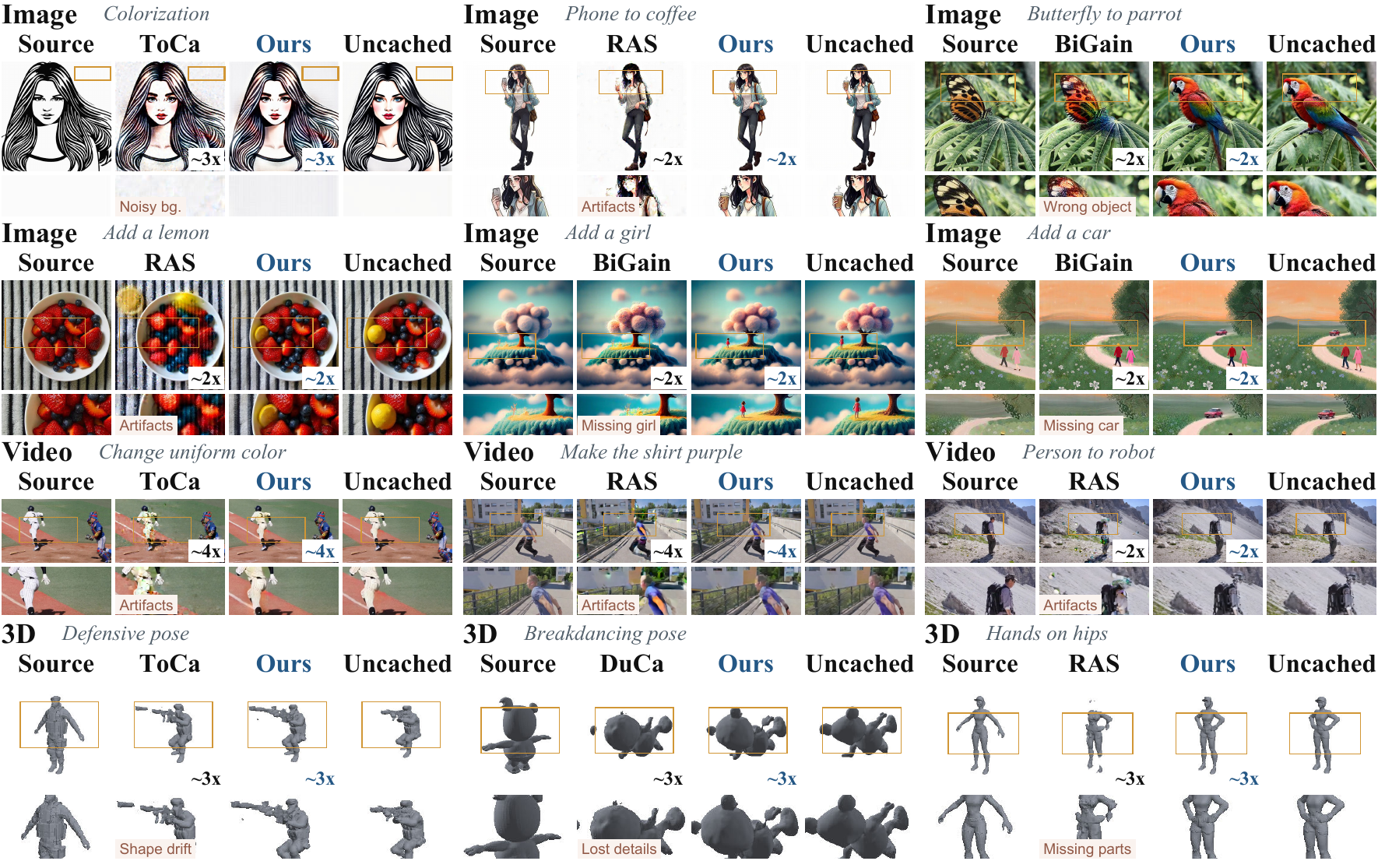}
\caption{\textbf{Qualitative comparisons across image,
video, and native 3D editing.}
Each example shows the source, caching host, host with
DiCa (Ours), and uncached reference.
Edit instructions and approximate speedups are shown
alongside the results.
Examples cover image colorization, object replacement
and addition, video appearance edits, and 3D pose changes.
DiCa better preserves the intended edits and local
details relative to uncached outputs.}
\label{fig:case_study}
\end{figure*}

\section{Introduction}

Instruction-guided editing across images, videos, and 3D assets is essential for content creation in gaming, film production, and virtual reality. Recent progress in flow-based generative models~\cite{lipman2022flow, flux2024, wan2025, hunyuan3d21} provides strong priors that enable training-free editing without model finetuning or manual masks. In particular, inversion-free paradigms such as FlowEdit~\cite{kulikov2025flowedit} directly evolve a source asset toward target semantics through coupled source and target trajectories. Yet, despite bypassing explicit inversion, evaluating dual transformer branches across dozens of sampling steps brings substantial computational cost, limiting their use in interactive and high-dimensional workflows.

A natural direction to reduce this bottleneck is training-free feature caching~\cite{toca, duca, taylorseer}, which reduces repeated computation through feature reuse, selective token refresh, or feature prediction. However, a key challenge is how existing accelerators select tokens during the editing process. Current token-wise caching frameworks, such as ToCa~\cite{toca} and DuCa~\cite{duca}, were designed for single-trajectory generation and do not explicitly account for the relative evolution of coupled editing trajectories. In the inversion-free editors considered here, we observe that resampling the shared noise changes norm-based token rankings, even when the editing state remains fixed. This motivates a refresh criterion that directly tracks editing-state changes.

To address this challenge, we propose \textbf{DiCa} (\textbf{Di}splacement-guided \textbf{Ca}ching), a training-free method for selecting which tokens to refresh. DiCa prioritizes tokens by their net editing-state displacement since the most recent full refresh. At each full-refresh step, it records the current editing state as an anchor. During subsequent partial-refresh steps, it ranks tokens by their root-mean-square (RMS) displacement from this anchor and refreshes the top-\(K\) tokens. The anchor remains fixed until the next full refresh, capturing net changes accumulated across intervening steps. Both branches use the same selected indices but maintain separate feature caches.
This prioritizes larger-displacement tokens
(Fig.~\ref{fig:token_selection}).

We support DiCa with both theoretical analysis and experiments. Under a fixed token budget and equal computation cost per token, we prove that our selection rule minimizes the total squared displacement of unrefreshed tokens. Through an explicit cache-error decomposition, we relate this quantity to single-step velocity and final trajectory error bounds under stated assumptions. Experiments on image editing with FLUX.1~\cite{flux2024}, video editing with Wan2.1~\cite{wan2025}, and native 3D editing with Hunyuan3D-2.1~\cite{hunyuan3d21} show consistent benefits. When integrated with ToCa~\cite{toca}, DuCa~\cite{duca}, RAS~\cite{ras} and BiGain~\cite{bigain}, DiCa reduces latent and perceptual errors from uncached editing outputs under comparable computational budgets and runtime, with further transfer to other flow-editing methods.

In summary, our contributions are as follows:

\noindent\ding{182} We introduce \textbf{DiCa}, an editing-aware cache refresh framework that uses anchored relative displacement between coupled trajectories to guide token refresh.

\noindent\ding{183} We prove that our selection minimizes residual displacement energy for a fixed number of refreshed tokens and derive velocity and trajectory error bounds under explicit assumptions.

\noindent\ding{184} We support DiCa as a plug-and-play refresh strategy for ToCa, DuCa, RAS and BiGain, improving fidelity to dense editing across image, video, and 3D tasks, with further transfer to FlowAlign and AnchorFlow editing methods.

\begin{figure*}
    \centering
    \includegraphics[width=\linewidth]{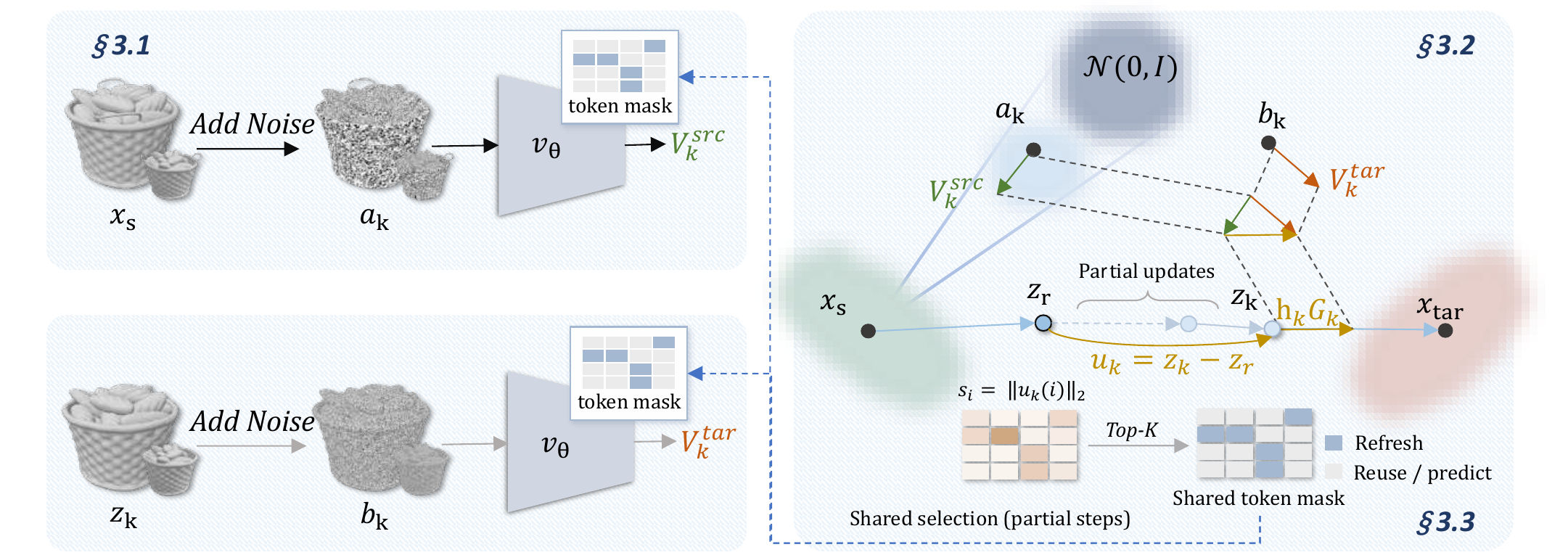}
\caption{\textbf{Overview of DiCa: Anchored Displacement-Guided Cache Refresh.}
Given the source asset $x_s$ and current editing state $z_k$,
the editor constructs coupled source and target inputs
$a_k$ and $b_k$ using shared noise.
DiCa anchors the source--target relative displacement
at the latest full-refresh step.
At subsequent partial-refresh steps, it ranks tokens
by the net change in this displacement and refreshes
the same top-$K$ positions in both branches.
Each branch maintains a separate feature cache to supply
the remaining tokens through reuse or prediction.
This selection prioritizes net changes since the full refresh
and minimizes residual displacement energy under a fixed
token budget and equal per-token cost.}
    \label{fig:placeholder}
\end{figure*}

\section{Related Work}
\label{sec:related_work}

\paragraph{Diffusion and Flow-Based Editing.}
Diffusion and flow models provide generative priors for images \cite{peebles2023scalable,esser2024scaling,flux2024}, videos \cite{yang2024cogvideox,wan2025}, and 3D assets \cite{xiang2024structured,zhao2025hunyuan3d}.
Training-free editors exploit these priors through inversion and feature control \cite{mokady2023null,hertz2022prompt,tumanyan2023plug,geyer2023tokenflow}, with recent extensions to rectified-flow inversion \cite{rout2024semantic,wang2024taming,deng2024fireflow}.
Inversion-free alternatives include FlowEdit \cite{kulikov2025flowedit}, which uses source--target velocity differences, and FlowAlign \cite{kim2025flowalign}, which regularizes editing trajectories.
For video, FlowDirector \cite{li2025flowdirector} combines spatial masking with enhanced guidance, while FlowAnchor \cite{chen2026flowanchor} stabilizes edit localization and strength.
AnchorFlow \cite{zhou2025anchorflow} introduces latent anchor alignment for 3D editing.
DiCa complements these editors by guiding token refresh through anchored relative displacement without altering update rules.

\paragraph{Feature Caching and Editing Acceleration.}
Training-free feature caching accelerates sampling through activation reuse. DeepCache~\cite{ma2024deepcache} exploits U-Net redundancy, while FORA~\cite{selvaraju2024fora}, TeaCache~\cite{liu2025teacache}, and AdaCache~\cite{kahatapitiya2024adacache} extend reuse to transformer-based generation. ToCa~\cite{toca} and DuCa~\cite{duca} selectively recompute tokens, while RAS~\cite{ras} updates selected regions and reuses outputs elsewhere. BiGain~\cite{bigain} combines token merging with key--value downsampling, and TaylorSeer~\cite{taylorseer} forecasts features from temporal histories. For editing, EEdit~\cite{yan2025eedit} combines spatial locality caching with inversion step skipping, while SA-Edit~\cite{song2026saedit} uses spatial scaling and refinement. DiCa studies refresh selection within inversion-free coupled flow editing while preserving the editor's update rule and spatial resolution. Generation-oriented scores do not explicitly separate editing-induced changes from step-wise noise resampling. DiCa cancels shared noise and measures net displacement since the latest full refresh to guide computation. This criterion integrates with ToCa, DuCa, RAS and BiGain without attention-map extraction, reducing cache-induced errors across image, video and native 3D editing.

\section{Methodology}
\label{sec:method}

Our goal is to accelerate coupled flow editing while preserving
the output of the original editing process.
We first formulate this goal as trajectory preservation
(\S\ref{sec:editing_objective}).
We then derive an editing-aware token-selection criterion
from error propagation and anchored relative displacement
(\S\ref{sec:selection_derivation}).
Finally, we describe how DiCa integrates this criterion
into existing caching frameworks
(\S\ref{sec:dica_execution}).

\begin{figure*}
    \centering
    \includegraphics[width=\linewidth]{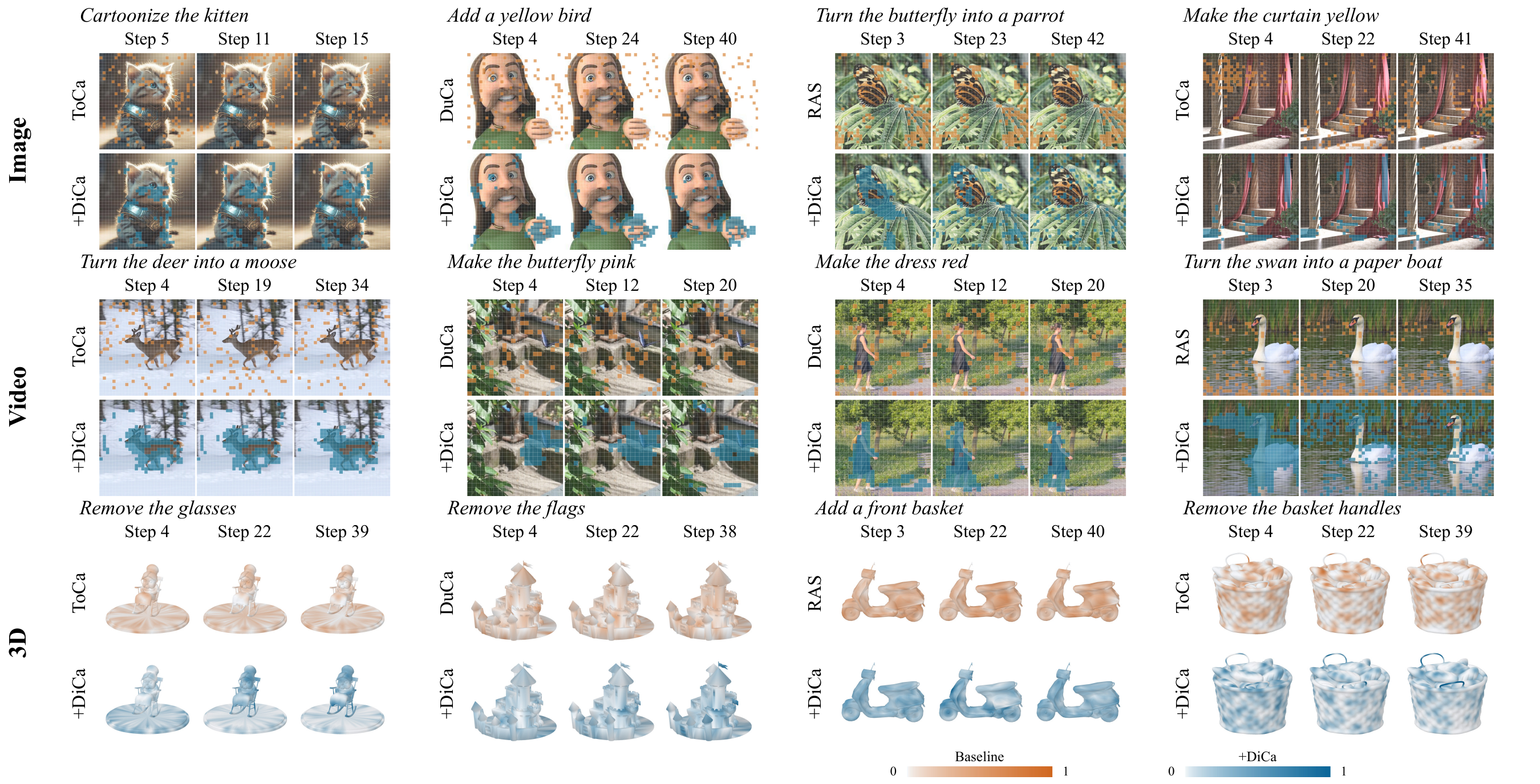}
\caption{\textbf{Refresh patterns across denoising steps.}
Rows show image, video, and native 3D editing, with four
examples per modality.
Each example compares a caching host (top, orange) with its
DiCa variant (bottom, blue) at three recorded steps.
The host name appears beside the upper panels, and step
indices are shown above the columns.
Image and video overlays mark refreshed token cells on
source RGB proxies; video panels show a representative
temporal latent slice.
For 3D, surface colors visualize spatially smoothed
fractions of selected initial encoder query anchors,
using a shared $[0,1]$ range and display mapping. Visualization details are provided in Appendix~\ref{app:visualizations}.}
    \label{fig:token_selection}
\end{figure*}

\subsection{Editing Objective}
\label{sec:editing_objective}

\paragraph{Coupled Flow Editing.}
Let $x_s\in\mathbb{R}^{M\times D}$ denote a source asset
with $M$ tokens of dimension $D$.
Starting from $z_0=x_s$, coupled flow editors construct
source and target inputs at each step~\cite{kulikov2025flowedit,zhou2025anchorflow}:
\begin{equation}
 a_k=(1-t_k)x_s+t_k\xi_k,\qquad b_k=z_k+a_k-x_s,
 \label{eq:coupled_inputs}
\end{equation}
where $\xi_k\sim\mathcal{N}(0,I)$ is resampled across steps
and shared within each source--target pair.
We denote by $G_k(z_k)$ the editing direction computed
without feature caching, incorporating the editor's
source--target velocity combination and guidance.
The corresponding state update is
$z_{k+1}=z_k+h_kG_k(z_k)$,
where $h_k=t_{k+1}-t_k<0$ under a decreasing time schedule.

\paragraph{Trajectory Preservation.}
Feature caching reduces cost through full refreshes,
partial updates, and host-specific reuse steps.
A full refresh recomputes all $M$ tokens.
A partial refresh recomputes only $K_k$ selected tokens,
while the host supplies cached features for the others.
Let $\mathcal{P}$ denote the partial-refresh steps.
Our objective is:
\begin{equation}
 \min_{\{S_k\}_{k\in\mathcal{P}}}
 \|z_N-z_N^{\mathrm{Dense}}\|_F^2,
 \quad |S_k|=K_k,
 \label{eq:editing_objective}
\end{equation}
Here $z_k$ denotes the accelerated state from this point onward.
The dense and accelerated runs share the same initial state
and noise draws. We keep the refresh schedule and token budgets
fixed and seek a selection rule that preserves the corresponding
dense editing trajectory.

\begin{table*}[t]
\centering
\caption{\textbf{Comparison with ToCa and DuCa.}
Experiments use 512-pixel images,
$832\times480$ videos with 17 frames, and 4096-token
native 3D latents, with 42, 35, and 40 editing steps,
respectively.
MSE, PSNR, and LPIPS measure fidelity to dense outputs.
DINO-T measures similarity to dense outputs; CLIP-E and
DINO-S measure editing direction and source similarity.
Parentheses following MSE, LPIPS, and DINO-T report
relative changes from the host.
Blue denotes DiCa; bold marks pairwise best values,
including rounded ties.
Latency excludes encoding and decoding.
Registered-operator FLOPs are per edit and are equal
within each ToCa/DuCa pair.}
\label{tab:main}

\begingroup
\footnotesize
\setlength{\tabcolsep}{2pt}
\renewcommand{\arraystretch}{1.14}
\def\gain#1{\raisebox{0ex}{\tiny #1}}

\resizebox{\textwidth}{!}{%
\begin{tabular}{lrrrrrrrrrr}
\toprule
\rowcolor{DiCaHead}
& \multicolumn{3}{c}{Efficiency}
& \multicolumn{3}{c}{Editing quality}
& \multicolumn{4}{c}{Semantic alignment and preservation}\\
\cmidrule(lr){2-4}
\cmidrule(lr){5-7}
\cmidrule(lr){8-11}
\rowcolor{DiCaHead}
Method
& \shortstack{Latency (s)$\downarrow$}
& Speedup$\uparrow$
& TFLOPs$\downarrow$
& MSE$\downarrow$
& PSNR$\uparrow$
& LPIPS$\downarrow$
& CLIP-T$\uparrow$
& DINO-T$\uparrow$
& CLIP-E$\uparrow$
& DINO-S$\uparrow$\\
\midrule

\multicolumn{11}{l}{\textit{Image (PIE-Bench)}}\\
Uncached
& 25.022 & 1.00$\times$ & 1806.22
& - & - & -
& 0.27141 & 1.00000 & 0.23030 & 0.66998\\
ToCa~\cite{toca} {\scriptsize(ICLR'25)}
& \textbf{6.960} & \textbf{3.59}$\times$ & \textbf{190.80}
& 0.40570 & 16.741 & 0.47326
& 0.26831 & 0.57214 & \textbf{0.14559} & 0.55834\\
\rowcolor{DiCaSky}
ToCa + DiCa
& 6.966 & \textbf{3.59}$\times$ & \textbf{190.80}
& \textbf{0.32838}\,\gain{(-19.1\%)}
& \textbf{17.202}
& \textbf{0.39615}\,\gain{(-16.3\%)}
& \textbf{0.26969}
& \textbf{0.62024}\,\gain{(+8.4\%)}
& 0.13786 & \textbf{0.62617}\\
DuCa~\cite{duca} {\scriptsize(TIP'26)}
& 6.177 & 4.05$\times$ & \textbf{356.46}
& 0.14745 & 19.619 & 0.24568
& 0.25769 & 0.84277 & \textbf{0.20404} & 0.61356\\
\rowcolor{DiCaSky}
DuCa + DiCa
& \textbf{6.146} & \textbf{4.07}$\times$ & \textbf{356.46}
& \textbf{0.12308}\,\gain{(-16.5\%)}
& \textbf{20.247}
& \textbf{0.21381}\,\gain{(-13.0\%)}
& \textbf{0.27111}
& \textbf{0.87846}\,\gain{(+4.2\%)}
& 0.20164 & \textbf{0.66055}\\

\midrule

\multicolumn{11}{l}{\textit{Video (FiVE-Bench)}}\\
Uncached
& 70.242 & 1.00$\times$ & 4425.92
& - & - & -
& 0.28113 & 1.00000 & 0.11987 & 0.84097\\
ToCa~\cite{toca} {\scriptsize(ICLR'25)}
& 18.901 & \textbf{3.72}$\times$ & \textbf{145.60}
& 0.04163 & 22.077 & 0.22147
& 0.26717 & 0.64740 & 0.06307 & 0.60697\\
\rowcolor{DiCaSky}
ToCa + DiCa
& \textbf{18.896} & \textbf{3.72}$\times$ & \textbf{145.60}
& \textbf{0.01587}\,\gain{(-61.9\%)}
& \textbf{26.715}
& \textbf{0.06373}\,\gain{(-71.2\%)}
& \textbf{0.27228}
& \textbf{0.86650}\,\gain{(+33.8\%)}
& \textbf{0.06562} & \textbf{0.86158}\\
DuCa~\cite{duca} {\scriptsize(TIP'26)}
& 16.941 & \textbf{4.15}$\times$ & \textbf{589.75}
& 0.01893 & 26.320 & 0.09333
& 0.26948 & 0.82438 & 0.06783 & 0.78519\\
\rowcolor{DiCaSky}
DuCa + DiCa
& \textbf{16.919} & \textbf{4.15}$\times$ & \textbf{589.75}
& \textbf{0.01281}\,\gain{(-32.3\%)}
& \textbf{27.558}
& \textbf{0.05704}\,\gain{(-38.9\%)}
& \textbf{0.27286}
& \textbf{0.87372}\,\gain{(+6.0\%)}
& \textbf{0.07223} & \textbf{0.86362}\\

\midrule

\multicolumn{11}{l}{\textit{3D (Eval3DEdit)}}\\
Uncached
& 34.300 & 1.00$\times$ & 2910.16
& - & - & -
& 0.23156 & 1.00000 & 0.04113 & 0.75055\\
ToCa~\cite{toca} {\scriptsize(ICLR'25)}
& \textbf{8.753} & \textbf{3.92}$\times$ & \textbf{587.44}
& 1.08205 & 17.584 & 0.21147
& 0.18719 & 0.61658 & 0.00906 & 0.57900\\
\rowcolor{DiCaSky}
ToCa + DiCa
& \textbf{8.753} & \textbf{3.92}$\times$ & \textbf{587.44}
& \textbf{0.98177}\,\gain{(-9.3\%)}
& \textbf{17.913}
& \textbf{0.19042}\,\gain{(-10.0\%)}
& \textbf{0.19215}
& \textbf{0.64994}\,\gain{(+5.4\%)}
& \textbf{0.00961} & \textbf{0.60291}\\
DuCa~\cite{duca} {\scriptsize(TIP'26)}
& 8.272 & \textbf{4.15}$\times$ & \textbf{618.06}
& 1.27794 & 17.223 & 0.19924
& 0.18377 & 0.62285 & 0.01771 & 0.55105\\
\rowcolor{DiCaSky}
DuCa + DiCa
& \textbf{8.264} & \textbf{4.15}$\times$ & \textbf{618.06}
& \textbf{1.10164}\,\gain{(-13.8\%)}
& \textbf{18.091}
& \textbf{0.18064}\,\gain{(-9.3\%)}
& \textbf{0.18931}
& \textbf{0.66188}\,\gain{(+6.3\%)}
& \textbf{0.02074} & \textbf{0.58091}\\
\bottomrule
\end{tabular}%
}
\endgroup
\vspace{-1em}
\end{table*}

\subsection{From Trajectory Error to Token Selection}
\label{sec:selection_derivation}

\paragraph{Step-Wise Error Accumulation.}
Let $\widehat G_k$ be the cached update field evaluated at $z_k$,
and define $\epsilon_k=\|\widehat G_k-G_k(z_k)\|_F$.
If $G_k$ is locally $\ell_k$-Lipschitz over the relevant states,
the trajectory error
$e_k=\|z_k-z_k^{\mathrm{Dense}}\|_F$ satisfies
\begin{equation}
 e_{k+1}\le(1+|h_k|\ell_k)e_k+|h_k|\epsilon_k.
 \label{eq:error_recurrence}
\end{equation}
Since $e_0=0$, repeated substitution gives
\begin{equation}
 e_N\le\sum_{k=0}^{N-1}|h_k|\epsilon_k
 \prod_{j=k+1}^{N-1}(1+|h_j|\ell_j).
 \label{eq:endpoint_error}
\end{equation}
This bounds the final-state error by accumulated approximation errors.
It motivates allocating the partial-refresh budget to control
the single-step error $\epsilon_k$.

\paragraph{State Changes Since Full Refresh.}
Let $r<k$ be the latest full-refresh step.
To connect token selection with $\epsilon_k$, consider a mixed state
\begin{equation}
 \bar z_{k,S}=z_r+P_S(z_k-z_r),
 \label{eq:mixed_state}
\end{equation}
where $P_S$ keeps selected token coordinates and sets
the others to zero.
This state uses current values on $S$ and anchor values elsewhere.
At fixed time, noise, and conditioning, local $L_k$-Lipschitz
continuity of the dense field gives
\begin{equation}
 \begin{split}
 \epsilon_k(S)
 &\le L_k\|(I-P_S)(z_k-z_r)\|_F+\eta_k(S),\\
 \eta_k(S)
 &=\|\widehat G_{k,S}-G_k(\bar z_{k,S})\|_F.
 \end{split}
 \label{eq:local_error}
\end{equation}
Here $\eta_k(S)$ captures the discrepancy between cached
execution and dense mixed-state evaluation.
Diagnostics show a high positive association
between omitted displacement and $\eta_k(S)$
(Appendix~\ref{app:cache_residual}).
The full derivation is provided in
Appendix~\ref{app:mixed_state}.
The first term measures the state change left on unrefreshed
tokens. We therefore use its squared magnitude as the
selection objective:
\begin{equation}
 E_k(S)=\|(I-P_S)(z_k-z_r)\|_F^2.
 \label{eq:selection_objective}
\end{equation}
We next interpret this state change through the coupled
editing trajectories.

\paragraph{Anchored Editing-State Displacement.}
A single-branch temporal difference mixes editing motion
with newly sampled noise.
From Eq.~\eqref{eq:coupled_inputs},
\begin{equation}
 \begin{split}
 b_k-b_r={}&(z_k-z_r)-(t_k-t_r)x_s\\
 &+t_k\xi_k-t_r\xi_r.
 \end{split}
 \label{eq:noisy_difference}
\end{equation}
The within-step relative state satisfies:
\begin{equation}
 d_k=b_k-a_k=z_k-x_s.
 \label{eq:relative_state}
\end{equation}
The shared noise cancels. Anchoring this relative state
at the latest full refresh gives:
\begin{equation}
 \begin{split}
 u_k&=d_k-d_r=z_k-z_r\\
 &=\sum_{j=r}^{k-1}(z_{j+1}-z_j)
 =\sum_{j=r}^{k-1}h_j\widehat G_j.
 \end{split}
 \label{eq:anchored_displacement}
\end{equation}
We call $u_k$ the \emph{anchored net displacement}.
It measures net editing motion since the full refresh,
excluding changes already present at step $r$.
Unlike path length, which sums step-wise norms,
it sums state increments before taking the norm,
retaining their directional cancellation.

\paragraph{Optimal Displacement Selection.}
Substituting $u_k$ into Eq.~\eqref{eq:selection_objective} yields:
\begin{equation}
 E_k(S)=\sum_{i=1}^{M}\|u_k(i)\|_2^2
       -\sum_{i\in S}\|u_k(i)\|_2^2.
 \label{eq:omitted_energy}
\end{equation}
The total energy is fixed at step $k$.
With equal token cost and $|S|=K_k$, minimizing $E_k(S)$
is equivalent to selecting the $K_k$ tokens with the largest
displacement energy.
For equal-dimensional tokens, this gives the RMS score
and refresh set:
\begin{equation}
 s_{k,i}=\frac{\|u_k(i)\|_2}{\sqrt D},\qquad
 S_k^*=\operatorname{TopK}_i(s_{k,i},K_k).
 \label{eq:selection_rule}
\end{equation}
So, this selection minimizes the residual displacement energy.
Through Eqs.~\eqref{eq:local_error} and~\eqref{eq:endpoint_error},
it controls the displacement-dependent term in the trajectory
error bound. This gives a direct link between our refresh
criterion and the goal of preserving dense editing behavior.

\def\gain#1{\raisebox{0ex}{\tiny #1}}

\begin{table*}[t]
\centering

\caption{\textbf{Further Comparison with RAS and BiGain.}
Settings: 512-pixel images, $832\times480$
17-frame videos, and 4096-token 3D latents, with
42/35/40 editing steps.
$\dagger$: ABM-inspired BiGain adaptation, details in the appendix.
DINO-T measures similarity to uncached outputs;
CLIP-E/DINO-S measure editing direction/source similarity.
Parentheses give relative changes in MSE, LPIPS, and DINO-T.
Blue denotes DiCa; bold marks pairwise best values, including ties.
Latency excludes encoding/decoding; FLOPs are per edit.
Uncached timings use the corresponding evaluation batches.}

\label{tab:main2}

\begingroup
\footnotesize
\setlength{\tabcolsep}{2pt}
\renewcommand{\arraystretch}{1.14}
\def\gain#1{\raisebox{0ex}{\tiny #1}}

\resizebox{\textwidth}{!}{%
\begin{tabular}{lrrrrrrrrrr}
\toprule
\rowcolor{DiCaHead}
& \multicolumn{3}{c}{Efficiency}
& \multicolumn{3}{c}{Editing quality}
& \multicolumn{4}{c}{Semantic alignment and preservation}\\
\cmidrule(lr){2-4}
\cmidrule(lr){5-7}
\cmidrule(lr){8-11}
\rowcolor{DiCaHead}
Method
& \shortstack{Latency (s)$\downarrow$}
& Speedup$\uparrow$
& TFLOPs$\downarrow$
& MSE$\downarrow$
& PSNR$\uparrow$
& LPIPS$\downarrow$
& CLIP-T$\uparrow$
& DINO-T$\uparrow$
& CLIP-E$\uparrow$
& DINO-S$\uparrow$\\
\midrule

\multicolumn{11}{l}{\textit{Image (PIE-Bench)}}\\
Uncached
& 24.919 & 1.00$\times$ & 1806.22
& - & - & -
& 0.27141 & 1.00000 & 0.23030 & 0.66998\\
RAS~\cite{ras} {\scriptsize(CVPR'26)}
& 12.970 & \textbf{1.92}$\times$ & \textbf{801.44}
& 0.29901 & 17.078 & 0.40905
& \textbf{0.27147} & 0.64686
& \textbf{0.17488} & 0.58857\\
\rowcolor{DiCaSky}
RAS + DiCa
& \textbf{12.962} & \textbf{1.92}$\times$ & \textbf{801.44}
& \textbf{0.14471}\,\gain{(-51.6\%)}
& \textbf{19.678}
& \textbf{0.29830}\,\gain{(-27.1\%)}
& 0.26846
& \textbf{0.76560}\,\gain{(+18.4\%)}
& 0.15769 & \textbf{0.69527}\\
BiGain$^{\dagger}$~\cite{bigain} {\scriptsize(CVPR'26)}
& 23.490 & 1.06$\times$ & 1351.40
& 0.10887 & 20.562 & 0.23732
& 0.25178 & 0.73697 & 0.05978 & \textbf{0.86498}\\
\rowcolor{DiCaSky}
BiGain$^{\dagger}$ + DiCa
& \textbf{21.172} & \textbf{1.18}$\times$ & \textbf{1351.14}
& \textbf{0.09262}\,\gain{(-14.9\%)}
& \textbf{21.657}
& \textbf{0.20409}\,\gain{(-14.0\%)}
& \textbf{0.26766}
& \textbf{0.84800}\,\gain{(+15.1\%)}
& \textbf{0.16498} & 0.78410\\
\midrule

\multicolumn{11}{l}{\textit{Video (FiVE-Bench)}}\\
Uncached
& 69.446 & 1.00$\times$ & 4425.92
& - & - & -
& 0.28113 & 1.00000 & 0.11987 & 0.84097\\
RAS~\cite{ras} {\scriptsize(CVPR'26)}
& 17.964 & \textbf{3.87}$\times$ & \textbf{1003.42}
& 0.02699 & 23.637 & 0.16571
& 0.27179 & 0.76613 & 0.08523 & 0.69766\\
\rowcolor{DiCaSky}
RAS + DiCa
& \textbf{17.958} & \textbf{3.87}$\times$ & \textbf{1003.42}
& \textbf{0.00468}\,\gain{(-82.7\%)}
& \textbf{30.454}
& \textbf{0.04259}\,\gain{(-74.3\%)}
& \textbf{0.27655}
& \textbf{0.93785}\,\gain{(+22.4\%)}
& \textbf{0.09067} & \textbf{0.84635}\\
BiGain$^{\dagger}$~\cite{bigain} {\scriptsize(CVPR'26)}
& 18.814 & 3.69$\times$ & 820.43
& 0.00662 & 29.587 & 0.04692
& 0.25915 & 0.86833 & 0.00351 & \textbf{0.96356}\\
\rowcolor{DiCaSky}
BiGain$^{\dagger}$ + DiCa
& \textbf{18.634} & \textbf{3.73}$\times$ & \textbf{820.41}
& \textbf{0.00628}\,\gain{(-5.2\%)}
& \textbf{29.794}
& \textbf{0.04455}\,\gain{(-5.1\%)}
& \textbf{0.25933}
& \textbf{0.86927}\,\gain{(+0.1\%)}
& \textbf{0.00389} & 0.86458\\
\midrule

\multicolumn{11}{l}{\textit{3D (Eval3DEdit)}}\\
Uncached
& 33.792 & 1.00$\times$ & 2910.16
& - & - & -
& 0.23156 & 1.00000 & 0.04113 & 0.75055\\
RAS~\cite{ras} {\scriptsize(CVPR'26)}
& \textbf{7.729} & \textbf{4.37}$\times$ & \textbf{520.09}
& 1.83238 & 16.282 & 0.22948
& 0.18478 & 0.56729 & 0.01828 & 0.49415\\
\rowcolor{DiCaSky}
RAS + DiCa
& 7.731 & \textbf{4.37}$\times$ & \textbf{520.09}
& \textbf{0.72113}\,\gain{(-60.6\%)}
& \textbf{18.838}
& \textbf{0.16599}\,\gain{(-27.7\%)}
& \textbf{0.20097}
& \textbf{0.71047}\,\gain{(+25.2\%)}
& \textbf{0.03374} & \textbf{0.69761}\\
\bottomrule
\end{tabular}%
}
\endgroup
\vspace{1em}
\end{table*}

\subsection{Displacement-Guided Caching}
\label{sec:dica_execution}

DiCa applies Eq.~\eqref{eq:selection_rule} within the host's
cache execution. Full-refresh steps recompute all tokens
and reset the relative-state anchor. Partial-refresh steps
use $u_k$ to select tokens, while the anchor remains fixed
until the next full refresh.
The source and target branches share selected indices
but maintain separate feature caches.
Other reuse steps follow the host's original rules.
The anchored displacement is mapped to model tokens
before ranking.
Scoring costs $O(MD)$, followed by top-$K$ selection.
DiCa requires neither external edit masks nor attention-map
extraction and integrates with hosts such as
ToCa~\cite{toca} and DuCa~\cite{duca} without changing
the editing update rule.
The full procedure is provided in
Algorithm~\ref{alg:dica} of the Appendix.

\section{Experiments}
\label{sec:experiments}

We evaluate DiCa across image, video, and 3D editing
with four caching frameworks, test its transfer to other
flow-based editors, and analyze its components through ablation studies.

\subsection{Experimental Setup}
\label{sec:exp_setup}

\paragraph{Models and Tasks.}
We conduct image editing with FLUX.1~\cite{flux2024},
video editing with Wan2.1~\cite{wan2025}, and native 3D
editing with Hunyuan3D-2.1~\cite{hunyuan3d21}.
We evaluate on tasks from PIE-Bench~\cite{ju2024pnp},
FiVE-Bench~\cite{li2025five}, and Eval3DEdit~\cite{zhou2025anchorflow}.
We further evaluate transfer to AnchorFlow and FlowAlign
on 100 paired tasks per caching host within each editor.
Detailed configurations and protocols are
provided in Appendix~\ref{app:protocols}.

\paragraph{Baselines.}
We integrate DiCa with ToCa~\cite{toca}, DuCa~\cite{duca},
RAS~\cite{ras}, and BiGain~\cite{bigain}.
RAS and BiGain are adapted for editing, with BiGain using
an ABM-inspired implementation.
DiCa selects tokens using anchored relative displacement
and shares the selected indices across the source and
target branches, with separate feature caches for each branch.
We compare each host with its DiCa variant and use
uncached execution as the dense reference.

\paragraph{Metrics.}
We measure latent MSE against matched dense latents,
and PSNR and LPIPS against matched decoded dense outputs.
Task-wise win rate is the percentage of tasks on which
DiCa achieves lower latent MSE than its host.
We additionally report CLIP text alignment (CLIP-T)
and editing-direction scores (CLIP-E), DINO similarity
to dense outputs (DINO-T), and DINO similarity to source
content (DINO-S).
Runtime measures denoising latency, excluding model loading,
encoding, and decoding.
Speedup is the ratio of dense to cached runtime.
Parentheses report relative changes from the paired host.

\begin{table}[b]
\vspace{-1em}
\centering
\caption{\textbf{Transfer to Other Editing Methods.}
Each host and its DiCa variant are evaluated on the same
100 tasks within each editor, with matched refresh budgets.
Experimental configurations are provided in
Appendix~\ref{app:protocols}.
Parentheses report relative changes from the host.
Blue denotes DiCa; bold marks pairwise best values.
Win rate measures task-wise latent MSE wins.}
\label{tab:transfer}
\begingroup
\footnotesize
\setlength{\tabcolsep}{3pt}
\renewcommand{\arraystretch}{1.14}
\def\gain#1{\raisebox{0ex}{\tiny #1}}
\begin{tabular}{@{}lrrrr@{}}
\toprule
\rowcolor{DiCaHead}
Method
& MSE $\downarrow$
& PSNR $\uparrow$
& LPIPS $\downarrow$
& Win rate $\uparrow$\\
\midrule
\multicolumn{5}{@{}l}{\textit{AnchorFlow / 3D Editing}}\\
ToCa
& 0.4979 & 21.38 & 0.1098 & --\\
\rowcolor{DiCaSky}
\quad + DiCa
& \textbf{0.4730}\,\gain{(-5.01\%)}
& \textbf{21.40}
& \textbf{0.0992}\,\gain{(-9.60\%)}
& 92.0\%\\
DuCa
& 0.4933 & \textbf{21.42} & 0.1086 & --\\
\rowcolor{DiCaSky}
\quad + DiCa
& \textbf{0.4758}\,\gain{(-3.54\%)}
& 21.31
& \textbf{0.0916}\,\gain{(-15.63\%)}
& 98.0\%\\
\midrule
\multicolumn{5}{@{}l}{\textit{FlowAlign / Video Editing}}\\
RAS
& 0.004687 & 26.599 & 0.04635 & --\\
\rowcolor{DiCaSky}
\quad + DiCa
& \textbf{0.002375}\,\gain{(-49.33\%)}
& \textbf{33.228}
& \textbf{0.02615}\,\gain{(-43.58\%)}
& 100.0\%\\
BiGain$\dagger$
& 0.007268 & 28.524 & 0.04962 & --\\
\rowcolor{DiCaSky}
\quad + DiCa
& \textbf{0.006372}\,\gain{(-12.33\%)}
& \textbf{29.190}
& \textbf{0.04544}\,\gain{(-8.42\%)}
& 100.0\%\\
\bottomrule
\end{tabular}
\endgroup
\end{table}

\subsection{Comparison with Existing Caching Methods}
\label{sec:exp_main}

\paragraph{Quantitative Comparisons.}
Tables~\ref{tab:main} and~\ref{tab:main2} compare each
caching host with its DiCa variant.
DiCa lowers latent MSE and LPIPS and improves PSNR
in every reported host--modality pair, bringing the outputs
closer to uncached editing results.
The gains depend on the role of token selection in each host.
RAS performs partial updates at every non-full-refresh step,
so displacement-guided selection affects more steps and
produces the largest improvements.
The gains for ToCa and DuCa depend on their respective
refresh and reuse mechanisms.
For BiGain, selection mainly determines the computation
granularity of different tokens.
At higher compression levels, selection has less influence
on computation allocation, leading to smaller gains.
Overall, DiCa reallocates the existing refresh budget to
reduce latent errors and produce results closer to
uncached outputs in appearance.

\begin{figure}
    \centering
    \includegraphics[width=\linewidth]{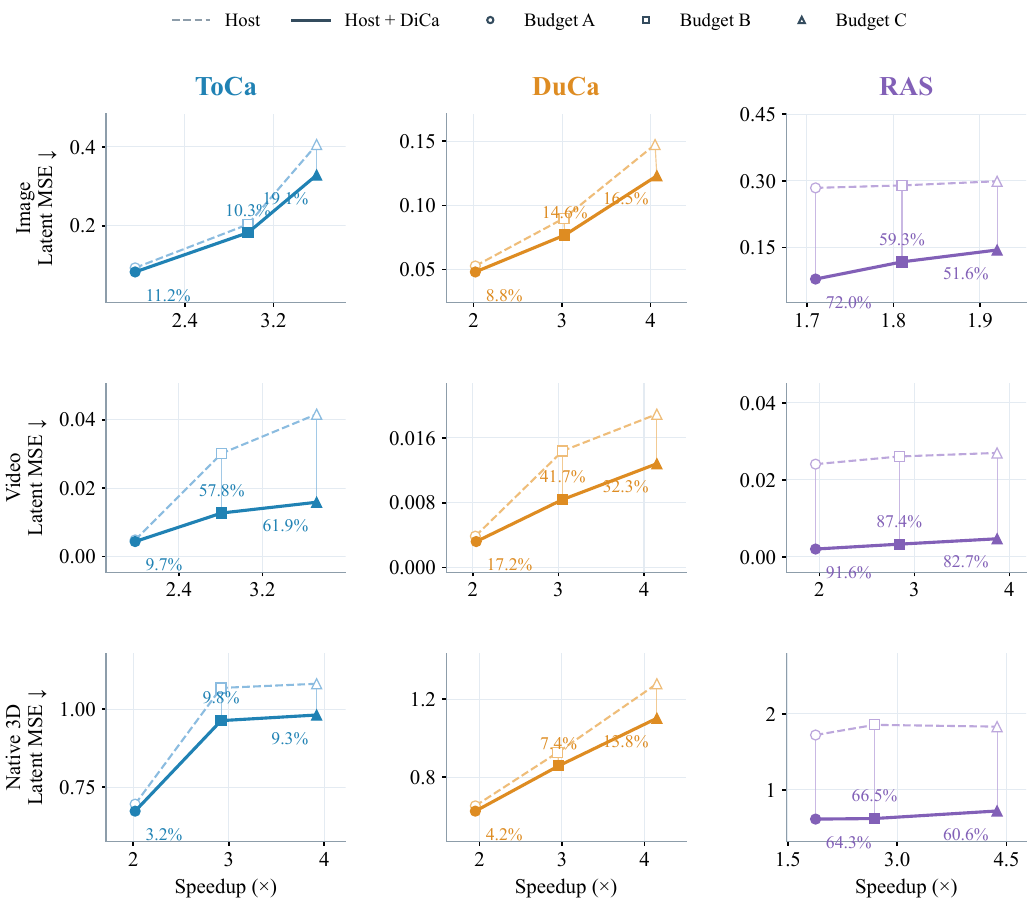}
    \caption{\textbf{Speed--Quality Trade-off across Refresh Budgets.}
Latent MSE versus speedup on 200 image, 200 video,
and 100 native 3D editing tasks.
Experiments use 512-pixel-long-side images,
Wan2.1-1.3B videos at $832\times480$ with 17 frames,
and 4096-token 3D latents.
Columns compare ToCa, DuCa, and RAS.
Dashed and solid lines denote the host and host with DiCa.
Circles, squares, and triangles indicate budget
configurations A, B, and C.
Percentages report relative MSE reductions from the
corresponding host.}
    \label{fig:speed_fidelity}
    \vspace{-1em}
\end{figure}

\paragraph{Quality--Efficiency Trade-off.}
Figure~\ref{fig:speed_fidelity} compares three refresh budgets.
For ToCa and DuCa, DiCa better preserves output quality
under aggressive acceleration by reallocating refresh
positions; the host outputs more often exhibit local
artifacts, grid-like textures, and noise.
For RAS, generation-oriented selection may fail to track
local changes along editing trajectories, allowing deviations
to propagate through repeated partial updates.
DiCa minimizes omitted-displacement energy at each partial
update, controlling the displacement-dependent term in
Eq.~\eqref{eq:local_error}.
This is consistent with its substantial gains across
all three modalities.
For BiGain, displacement-guided selection allocates
computation granularity across tokens.
As compression increases, the allocation that selection
can change becomes more limited, reducing the benefit;
Detailed results are provided in
Appendix~\ref{app:bigain_results}.
DiCa thus improves computation allocation with little
scoring overhead, preserving the host's acceleration
while improving editing fidelity.

\paragraph{Qualitative Comparisons.}
Figure~\ref{fig:case_study} compares each caching host
and its DiCa variant with the uncached reference.
In image editing, the hosts exhibit background noise,
incorrect object replacements, or missing additions,
while DiCa better preserves the intended edits.
In video editing, DiCa reduces local artifacts in
clothing recoloring and person replacement.
For 3D pose editing, it reduces shape drift, detail loss,
and missing parts, preserving geometry closer to
the uncached results.

\paragraph{Refresh Patterns across Denoising Steps.}
Figure~\ref{fig:token_selection} compares recorded refresh
selections with and without DiCa across three hosts and
twelve multimodal examples.
Image and video panels show token overlays around edited
subjects; 3D panels show smoothed selected-anchor fractions
on source surfaces.
Details are provided in Appendix~\ref{app:visualizations}.

\subsection{Transfer across Editing Methods}
\label{sec:exp_transfer}

Table~\ref{tab:transfer} evaluates DiCa on 100 paired tasks
per host within AnchorFlow and FlowAlign.
DiCa lowers latent MSE and LPIPS in every comparison.
PSNR also improves in most settings, with a slight decrease
for DuCa within AnchorFlow.
These results show that displacement-guided selection
reduces cache-induced errors across different flow-based
editors.

\subsection{Ablation Studies and Analysis}
\label{sec:exp_ablation}

\paragraph{Selection Stability under Shared Noise.}
With editing states and conditions fixed, we resample
shared noise across 60 FLUX cases.
DiCa retains approximately 98.8\% of selected tokens
in BF16, versus 36.5\%--48.3\% for single-branch criteria;
the FP32 control reaches 100\%
(Table~\ref{tab:noise_stability}).
Details are provided in Appendix~\ref{app:noise_stability}.

\paragraph{Shared Selection versus Displacement Scoring.}
Table~\ref{tab:shared} shows that shared selection lowers
latent MSE in the final editing state, but its improvements
in PSNR and LPIPS are limited, with slight deterioration
in some settings.
Replacing shared host selection with displacement scoring
further improves MSE, PSNR and LPIPS, with larger
gains for RAS.
Synchronizing refresh positions across branches therefore
provides a benefit, while selecting positions according
to editing displacement further reduces cache-induced
deviations.

\begin{table}[t]
\centering
\caption{\textbf{Effects of shared selection and displacement scoring.}
Results use 20 tasks with successful dense edits, averaged
over two seeds per task and then over tasks.
All variants within each host use the same refresh schedule
and token budget.
Independent selects positions separately in each branch.
Shared uses common positions for DuCa and averaged
branch scores for RAS.
DiCa selects shared positions by anchored displacement.
Blue denotes DiCa; bold marks the best value in each group.}
\label{tab:shared}
\begingroup
\footnotesize
\setlength{\tabcolsep}{2.5pt}
\renewcommand{\arraystretch}{1.12}
\begin{tabular}{@{}lrrrrrr@{}}
\toprule
\rowcolor{DiCaHead}
& \multicolumn{3}{c}{Image}
& \multicolumn{3}{c}{3D}\\
\cmidrule(lr){2-4}\cmidrule(l){5-7}
\rowcolor{DiCaHead}
Selection
& MSE$\downarrow$ & PSNR$\uparrow$ & LPIPS$\downarrow$
& MSE$\downarrow$ & PSNR$\uparrow$ & LPIPS$\downarrow$\\
\midrule

\multicolumn{7}{@{}l}{\textit{DuCa}}\\
Independent
& 0.08998 & 21.149 & 0.15694
& 0.92750 & 19.799 & 0.13587\\
Shared
& 0.08743 & 21.166 & 0.15327
& 0.89220 & 19.784 & 0.13646\\
\rowcolor{DiCaSky}
DiCa
& \textbf{0.08186} & \textbf{21.532} & \textbf{0.14956}
& \textbf{0.85854} & \textbf{20.013} & \textbf{0.13425}\\
\midrule

\multicolumn{7}{@{}l}{\textit{RAS}}\\
Independent
& 0.28969 & 17.172 & 0.39901
& 1.85579 & 14.810 & 0.27651\\
Shared
& 0.24500 & 17.790 & 0.35984
& 1.36707 & 16.129 & 0.23333\\
\rowcolor{DiCaSky}
DiCa
& \textbf{0.11803} & \textbf{20.545} & \textbf{0.26522}
& \textbf{0.62159} & \textbf{18.874} & \textbf{0.17416}\\
\bottomrule
\end{tabular}
\endgroup
\vspace{-1em}
\end{table}

\paragraph{Effect of Selection Criterion.}
Under matched refresh schedules and token budgets,
anchored net displacement achieves the lowest latent MSE
and highest PSNR in all four combinations of two hosts
and two modalities, and the lowest LPIPS in three
of the four groups (Table~\ref{tab:ablation}).
Compared with accumulated path length, unanchored
displacement, and value norms, these results support
anchoring at the latest full refresh and retaining
directional cancellation when accumulating displacement.
They provide empirical support for allocating refresh
budgets according to net editing-state changes.

\begin{table}[t]
\centering
\caption{\textbf{Effect of token-selection criterion.}
Results are averaged over two seeds per task and then
over 20 tasks per modality.
All criteria within each host use the same refresh schedule,
token budget, and shared selection across branches.
Starvation weighting is disabled for all RAS variants.
Blue denotes anchored net displacement;
bold marks the best value within each group.}
\label{tab:ablation}
\begingroup
\footnotesize
\setlength{\tabcolsep}{2.5pt}
\renewcommand{\arraystretch}{1.12}
\begin{tabular}{@{}lrrrrrr@{}}
\toprule
\rowcolor{DiCaHead}
& \multicolumn{3}{c}{Video}
& \multicolumn{3}{c}{3D}\\
\cmidrule(lr){2-4}\cmidrule(l){5-7}
\rowcolor{DiCaHead}
Criterion
& MSE$\downarrow$ & PSNR$\uparrow$ & LPIPS$\downarrow$
& MSE$\downarrow$ & PSNR$\uparrow$ & LPIPS$\downarrow$\\
\midrule

\multicolumn{7}{@{}l}{\textit{ToCa}}\\
Random
& 0.01458 & 27.331 & 0.05942
& 1.01290 & 19.033 & 0.15415\\
Uniform
& 0.01485 & 27.019 & 0.05983
& 1.02898 & 18.654 & 0.16638\\
Value norm
& 0.01421 & 27.199 & 0.05878
& 1.02494 & 19.017 & 0.15780\\
Unanchored
& 0.01354 & 27.380 & 0.05727
& 1.00200 & 18.889 & 0.15845\\
Path
& 0.01344 & 27.376 & 0.05717
& 0.99702 & 18.990 & 0.16323\\
\rowcolor{DiCaSky}
Net (ours)
& \textbf{0.01271} & \textbf{27.582} & \textbf{0.05702}
& \textbf{0.98518} & \textbf{19.069} & \textbf{0.15338}\\
\midrule

\multicolumn{7}{@{}l}{\textit{RAS}}\\
Random
& 0.00842 & 27.837 & 0.05842
& 1.05825 & 19.109 & \textbf{0.14786}\\
Uniform
& 0.01578 & 25.612 & 0.08058
& 1.24068 & 17.184 & 0.20691\\
Value norm
& 0.01155 & 27.472 & 0.06865
& 1.21035 & 17.816 & 0.18089\\
Unanchored
& 0.00425 & 31.481 & 0.03990
& 0.69982 & 18.249 & 0.19303\\
Path
& 0.00433 & 31.229 & 0.04093
& 0.71948 & 19.112 & 0.15976\\
\rowcolor{DiCaSky}
Net (ours)
& \textbf{0.00362} & \textbf{31.868} & \textbf{0.03549}
& \textbf{0.63305} & \textbf{19.497} & 0.16117\\
\bottomrule
\end{tabular}
\endgroup
\vspace{-1em}
\end{table}

\paragraph{Cache Residual Analysis.}
To examine the relationship between the displacement proxy
and actual cache error, we measure the residual in
Eq.~\eqref{eq:local_error} under matched states,
cache histories, and refresh budgets.
DiCa reduces the mean residual by 5.39\% for ToCa
and 6.52\% for DuCa, alongside lower actual update errors.
In these controlled experiments, displacement-guided
selection reduces both omitted displacement and the
mean cache residual.
The full protocol and grouped results are provided in
Appendix~\ref{app:cache_residual}.

\section{Limitations}
DiCa improves token selection within a given refresh budget,
but long intervals between full refreshes can still allow
cache errors to accumulate.
Our evaluation covers inversion-free flow editing,
extending the criterion to inversion-based diffusion
editing remains future work.

\section{Conclusion}
We presented DiCa, a training-free refresh strategy
that reduces cache-induced errors in coupled flow editing.
By tracking anchored net displacement and sharing refresh
positions across branches, DiCa allocates computation to
evolving editing regions and minimizes unrefreshed
displacement energy under a fixed, equal-cost token budget.
Experiments across image, video, and native 3D editing
show improved fidelity to uncached outputs while retaining
the acceleration of existing caching hosts, with further
transfer to AnchorFlow and FlowAlign.

\section*{LLM Usage Statement}
We used OpenAI Codex to assist with manuscript revision,
figure and table presentation, and coding.
The authors carefully reviewed the assisted content,
checked factual accuracy and code correctness,
and verified the validity of the data and experimental results.
The authors take full responsibility for the submitted work
and will publicly release the code to support reproducibility.

{
    \small
    \bibliographystyle{ieeenat_fullname}
    \bibliography{main}
}

\clearpage

\maketitlesupplementary

\section{Additional Derivations}
\label{app:derivations}

We derive the trajectory error bound and displacement-based
selection rule presented in the main paper.
The notation follows the main text.
Comparisons within a step use the same timestep, noise draw,
and source and target conditions.

\subsection{Notation and Assumptions}

Let $z_k^{\mathrm{Dense}}$ denote the state obtained without
feature caching and $z_k$ the accelerated state.
The two runs start from the same source and use the same
random inputs.
The field $G_k(z)$ includes the editor's velocity composition
and guidance, and $\widehat G_{k,S}$ denotes its cached
evaluation at $z_k$ with refresh set $S$.
The signed step size is $h_k=t_{k+1}-t_k$.

We assume that $G_k$ is locally Lipschitz on a region
containing the states used in each comparison.
For a differentiable field, a bounded Jacobian on the
connecting segments is sufficient.
The constants may vary with the timestep, conditioning,
and noise realization.

\subsection{Trajectory Error Propagation}
\label{app:trajectory_proof}

The uncached and accelerated updates are
\begin{align}
z_{k+1}^{\mathrm{Dense}}
&=z_k^{\mathrm{Dense}}+h_kG_k(z_k^{\mathrm{Dense}}),\\
z_{k+1}
&=z_k+h_k\widehat G_{k,S_k}.
\end{align}
Writing
$e_k=\|z_k-z_k^{\mathrm{Dense}}\|_F$ and
$\epsilon_k=\|\widehat G_{k,S_k}-G_k(z_k)\|_F$,
adding and subtracting $h_kG_k(z_k)$ gives
\begin{align}
e_{k+1}
&\le e_k+|h_k|\epsilon_k
+|h_k|\|G_k(z_k)-G_k(z_k^{\mathrm{Dense}})\|_F
\nonumber\\
&\le (1+|h_k|\ell_k)e_k+|h_k|\epsilon_k.
\label{eq:app_recurrence}
\end{align}
Since $e_0=0$, repeated substitution yields
\begin{equation}
e_N\le
\sum_{k=0}^{N-1}|h_k|\epsilon_k
\prod_{j=k+1}^{N-1}(1+|h_j|\ell_j).
\label{eq:app_endpoint}
\end{equation}
The empty product equals one.
This bound separates the local cache error from its
subsequent propagation and motivates controlling update
errors at partial-refresh steps.

\subsection{Mixed-State Error Decomposition}
\label{app:mixed_state}

Let $r<k$ be the latest full refresh and let $P_S$ be the
coordinate projection onto selected tokens.
Define
\begin{equation}
\bar z_{k,S}=z_r+P_S(z_k-z_r).
\end{equation}
The mixed state retains current values on $S$ and
full-refresh anchor values elsewhere.
Adding and subtracting its uncached field gives
\begin{align}
\epsilon_k(S)
&\le
\|\widehat G_{k,S}-G_k(\bar z_{k,S})\|_F
\nonumber\\
&\quad+
\|G_k(\bar z_{k,S})-G_k(z_k)\|_F
\nonumber\\
&\le
\eta_k(S)+L_k\|(I-P_S)(z_k-z_r)\|_F.
\label{eq:app_local}
\end{align}
Here
$\eta_k(S)=\|\widehat G_{k,S}-G_k(\bar z_{k,S})\|_F$
includes discrepancies arising from cached context,
layer interactions, temporal changes, and host-specific
execution.
Its dependence on $S$ is retained explicitly.

Combining Eqs.~\eqref{eq:app_endpoint}
and~\eqref{eq:app_local} bounds the endpoint error by
weighted contributions of
$L_k\sqrt{E_k(S_k)}+\eta_k(S_k)$, where
$E_k(S)=\|(I-P_S)(z_k-z_r)\|_F^2$.
DiCa optimizes the displacement term.
The remaining residual is measured separately in
Section~\ref{app:cache_residual}.

\subsection{Anchored Editing-State Displacement}

The coupled inputs satisfy
\begin{equation}
a_k=(1-t_k)x_s+t_k\xi_k,\qquad
b_k=z_k+a_k-x_s.
\end{equation}
Consequently, $d_k=b_k-a_k=z_k-x_s$.
Taking a temporal difference after this within-step
subtraction gives
\begin{equation}
u_k=d_k-d_r=z_k-z_r
=\sum_{j=r}^{k-1}(z_{j+1}-z_j).
\label{eq:app_net}
\end{equation}
For the stated Euler update, the last sum equals
$\sum_{j=r}^{k-1}h_j\widehat G_j$.
The equality involving actual state increments is also
the implementation reference when solver arithmetic
includes rounding.
Accumulation includes reuse steps as well as
partial-refresh steps.

Shared noise cancels in the branch difference,
giving $u_k=d_k-d_r=z_k-z_r$.
We compute $u_k$ directly from solver states.

\subsection{Optimality of Displacement Selection}
\label{app:topk}

For disjoint equal-dimensional tokens, define
$w_i=\|u_k(i)\|_2^2$.
Then
\begin{equation}
E_k(S)=
\sum_{i=1}^{M}w_i-\sum_{i\in S}w_i.
\end{equation}
Under equal token costs and $|S|=K$, a set containing
the $K$ largest weights minimizes $E_k$.
To see this, suppose a proposed set contains $i$ but
omits $j$ with $w_j>w_i$.
Exchanging $i$ for $j$ lowers the objective by $w_j-w_i$.
Repeating these exchanges produces a top-$K$ set.
Ties may be resolved arbitrarily without changing
the objective.

Ranking by $\|u_k(i)\|_2/\sqrt D$ gives the same set.
This proves the selection rule in
Eq.~\eqref{eq:selection_rule} under the stated equal-cost,
disjoint-token assumptions.

\section{Additional Implementation Details}
\label{app:implementation}

\subsection{Displacement-Guided Refresh}

Algorithm~\ref{alg:dica} implements the score in
Eq.~\eqref{eq:selection_rule} within each host's execution.
Full-refresh steps evaluate all tokens and save the
current state before integration.
At subsequent selection steps, DiCa ranks displacement
from this anchor.
The source and target branches share selected positions
but maintain separate feature computations and caches.
The anchor remains fixed until the next full refresh.
The editor retains its original guidance and velocity
composition.

DiCa replaces the host's token-selection criterion
while retaining its full-refresh schedule, token budget,
and cache execution.

\begin{algorithm}[t]
\caption{DiCa for Coupled Flow Editing}
\label{alg:dica}
\begin{algorithmic}[1]
\Require Source latent $x_s$; conditions $c_s,c_t$; schedule $\{t_k\}_{k=0}^{N}$; host $\mathcal H$ with step types $q_k$ and budgets $K_k$; decoder $\mathcal D$
\Ensure Edited asset $\mathcal D(z_N)$
\State $z_0\gets x_s$; $\mathcal C_s,\mathcal C_t\gets\emptyset$ \Comment{Separate caches}
\For{$k=0,\ldots,N-1$}
    \State Sample $\xi_k\sim\mathcal N(0,I)$
    \State $a_k\gets(1-t_k)x_s+t_k\xi_k$
    \State $b_k\gets z_k+a_k-x_s$; $h_k\gets t_{k+1}-t_k$
    \If{$q_k=\mathrm{full}$} \Comment{The first step is full}
        \State $r\gets k$; $z_r\gets z_k$ \Comment{Anchor before integration}
        \State $S_k\gets\{1,\ldots,M\}$
    \ElsIf{$q_k=\mathrm{partial}$}
        \State $u_k\gets z_k-z_r$
        \State $s_{k,i}\gets\operatorname{RMS}(\operatorname{TokenMap}(u_k)_i)$
        \State $S_k\gets\operatorname{TopK}(s_k,K_k)$
    \Else
        \State $S_k\gets\emptyset$ \Comment{Host reuse or prediction}
    \EndIf
    \State $(V_k^s,\mathcal C_s)\gets\mathcal H(a_k,t_k,c_s,\mathcal C_s,q_k,S_k)$
    \State $(V_k^t,\mathcal C_t)\gets\mathcal H(b_k,t_k,c_t,\mathcal C_t,q_k,S_k)$
    \State $\widehat G_k\gets\operatorname{ComposeEditor}(V_k^s,V_k^t,z_k,t_k)$
    \State $z_{k+1}\gets z_k+h_k\widehat G_k$
\EndFor
\State \Return $\mathcal D(z_N)$
\end{algorithmic}
\end{algorithm}

\subsection{Host Integration and Token Mapping}

\paragraph{ToCa and DuCa.}
The implementations use three execution modes.
Full refresh (F) performs complete computation and updates
the caches.
Partial refresh (P) reuses cached attention outputs,
recomputes the FFN/MLP at selected positions, and writes
the refreshed features back to the caches.
Aggressive reuse (R) reuses cached block residuals and
skips transformer-block computation.

ToCa executes F at the specified full-refresh steps
and P at every remaining step.
DuCa executes F at the specified steps and alternates
P and R according to the distance from the latest F:
odd distances use P and even distances use R.
The count resets at each F.
The DiCa variants preserve these execution rules,
including attention reuse at P steps.

\paragraph{RAS.}
The editing adaptation performs complete computation
at full-refresh steps and updates selected tokens at
every remaining step.
DiCa replaces the selection criterion while retaining
the full-refresh schedule and selected-token ratio.
The two branches share selected positions and maintain
separate feature caches.

\paragraph{BiGain adaptation.}
We implement an editing adaptation of BiGain's adaptive
block merging (ABM).
Low-importance spatial blocks are averaged into compact
tokens, whereas high-importance blocks retain their
original token resolution.
Source and target branches maintain separate feature
computations.

For FLUX, we use $2\times2$ spatial blocks, with block
importance obtained by maximum aggregation of token scores.
Attention retains full-resolution queries while compressing
spatial keys and values.
Image feed-forward layers use merge--compute--unmerge
execution, and text tokens remain uncompressed.

For Wan, we use $4\times4$ spatial blocks within each
temporal slice and preserve boundary tokens.
The adapter executes complete transformer blocks on
compact sequences and expands their updates back to the
full-resolution residual stream.
This block-level adaptation differs from the per-submodule
pooling used for FLUX.

DiCa replaces the importance score with anchored
displacement to determine which blocks retain fine-grained
computation.
The requested token budget, full-refresh schedule, and
merge/unmerge operations remain unchanged.
Displacement-based assignments are shared across branches
and layers.
The main tables mark this adaptation with $\dagger$.

\paragraph{Token representation.}
Image and video scores follow the model's spatial or
spatiotemporal token mapping.
Native 3D scores operate on vector-set latent tokens.
For the native 3D backbone, a prepended conditioning token
introduces an offset of one between latent indices and
transformer positions.
Conditioning tokens follow the executor's shared policy.
Mapping and scoring cost $O(MD)$, followed by top-$K$
selection.
Storing the state anchor requires $O(MD)$ elements.

\section{Supplementary Experimental Settings}
\label{app:protocols}

\subsection{Main Evaluation and Budget Sweep}

Table~\ref{tab:app_settings} summarizes the input and
sampling configurations.
The main evaluation uses 512-pixel-long-side images
and Wan2.1-1.3B videos.
The speed--quality sweep uses 512-pixel-long-side images
and Wan2.1-1.3B videos.
The remaining input settings and editing-step counts
are unchanged.

\begin{table*}[t]
\centering
\caption{\textbf{Configurations for the main evaluation
and speed--quality sweep.}
Image resolution is specified by the longest side;
video resolution is width $\times$ height.
Each accelerated output is compared with an uncached
reference under the same configuration.}
\label{tab:app_settings}
\begingroup
\footnotesize
\setlength{\tabcolsep}{6pt}
\renewcommand{\arraystretch}{1.16}
\begin{tabular}{@{}llllr@{}}
\toprule
Modality
& Editor
& Backbone
& Input setting
& Editing steps\\
\midrule
\multicolumn{5}{@{}l}{
\textit{Main evaluation
(Tables~\ref{tab:main} and~\ref{tab:main2})}}\\
Image
& FlowEdit
& FLUX.1-dev
& 512 pixels
& 42\\
Video
& FlowEdit
& Wan2.1-1.3B
& $832\times480$, 17 frames
& 35\\
3D
& FlowEdit
& Hunyuan3D-2.1
& 4096 tokens
& 40\\
\midrule
\multicolumn{5}{@{}l}{
\textit{Speed--Quality sweep
(Figure~\ref{fig:speed_fidelity})}}\\
Image
& FlowEdit
& FLUX.1-dev
& 512 pixels
& 42\\
Video
& FlowEdit
& Wan2.1-1.3B
& $832\times480$, 17 frames
& 35\\
3D
& FlowEdit
& Hunyuan3D-2.1
& 4096 tokens
& 40\\
\bottomrule
\end{tabular}
\endgroup
\end{table*}

\paragraph{Models and conditions.}
Image experiments use FLUX.1-dev with PIE-Bench editing
conditions.
Video experiments use Wan2.1 with FiVE-Bench source videos
and target prompts.
Native 3D experiments use Hunyuan3D-2.1 with Eval3DEdit
source and target conditions.
Each host/DiCa pair shares its input, conditions,
random seeds, and editing parameters.

\paragraph{Budget configurations.}
We evaluate three fixed budget configurations,
denoted A, B, and C.
Each host and its DiCa variant share the same full-refresh
schedule and token-computation or compression budget.
The speed--quality sweep uses 200 image, 200 video,
and 100 native 3D editing tasks, with the task set fixed
across configurations.

\subsection{ToCa and DuCa Execution Schedules}
\label{app:host_schedules}

Table~\ref{tab:app_toca_duca} lists the full-refresh
positions, partial-refresh ratios, and F/P/R counts.
Step indices start at zero.
At non-full-refresh steps, ToCa always executes P.
For DuCa, letting $r$ denote the latest full-refresh
step, step $k$ executes P when $k-r$ is odd and R when
$k-r$ is even.
Each host and its DiCa variant use exactly the same
configuration.

\begin{table*}[t]
\centering
\caption{\textbf{ToCa and DuCa budget configurations.}
F, P, and R denote full refresh, partial FFN/MLP refresh,
and aggressive block-residual reuse.
The ratio specifies the token fraction updated at P steps.
Full-refresh indices are zero-based.
Each configuration is shared by the host and its
DiCa variant.}
\label{tab:app_toca_duca}
\begingroup
\scriptsize
\setlength{\tabcolsep}{4pt}
\renewcommand{\arraystretch}{1.16}
\begin{tabular}{@{}llccp{0.62\textwidth}@{}}
\toprule
Host & Budget & P ratio & F/P/R & Full-refresh steps\\
\midrule
\multicolumn{5}{@{}l}{\textit{Image: 42 editing steps}}\\
ToCa & A & 10\% & 10/32/0
& 0, 1, 2, 8, 13, 19, 24, 30, 35, 41\\
ToCa & B & 10\% & 5/37/0
& 0, 1, 2, 22, 41\\
ToCa & C & 1\% & 4/38/0
& 0, 1, 2, 41\\
DuCa & A & 10\% & 18/15/9
& 0, 1, 2, 5, 7, 10, 12, 15, 18, 20, 23, 25, 28, 31,
33, 36, 38, 41\\
DuCa & B & 10\% & 11/16/15
& 0, 1, 2, 7, 12, 17, 22, 26, 31, 36, 41\\
DuCa & C & 10\% & 7/19/16
& 0, 1, 2, 12, 22, 31, 41\\
\midrule
\multicolumn{5}{@{}l}{\textit{Video: 35 editing steps}}\\
ToCa & A & 10\% & 11/24/0
& 0, 1, 2, 6, 10, 14, 18, 22, 26, 30, 34\\
ToCa & B & 10\% & 4/31/0
& 0, 1, 2, 34\\
ToCa & C & 1\% & 1/34/0
& 0\\
DuCa & A & 10\% & 14/11/10
& 0, 1, 2, 5, 8, 11, 14, 17, 19, 22, 25, 28, 31, 34\\
DuCa & B & 10\% & 7/16/12
& 0, 1, 2, 10, 18, 26, 34\\
DuCa & C & 10\% & 4/16/15
& 0, 1, 2, 34\\
\midrule
\multicolumn{5}{@{}l}{\textit{Native 3D: 40 editing steps}}\\
ToCa & A & 10\% & 16/24/0
& 0, 1, 2, 5, 8, 11, 13, 16, 19, 22, 25, 28, 30, 33,
36, 39\\
ToCa & B & 10\% & 9/31/0
& 0, 1, 2, 8, 14, 20, 27, 33, 39\\
ToCa & C & 10\% & 5/35/0
& 0, 1, 2, 20, 39\\
DuCa & A & 10\% & 18/15/7
& 0, 1, 2, 4, 7, 9, 12, 14, 17, 19, 22, 24, 27, 29,
32, 34, 37, 39\\
DuCa & B & 10\% & 11/16/13
& 0, 1, 2, 7, 11, 16, 20, 25, 30, 34, 39\\
DuCa & C & 10\% & 7/17/16
& 0, 1, 2, 11, 20, 30, 39\\
\bottomrule
\end{tabular}
\endgroup
\end{table*}

\subsection{RAS and BiGain Budget Configurations}

Table~\ref{tab:app_ras_bigain} lists the full-refresh
positions and token ratios for RAS and BiGain.
For RAS, the ratio specifies the fraction of tokens
selected for computation at non-full-refresh steps.
For BiGain, it specifies the target fraction retained
after merging, subject to block-wise rounding.
DiCa preserves these budgets and changes which tokens
or blocks receive fine-grained computation.

\begin{table}[t]
\centering
\caption{\textbf{RAS and BiGain budget configurations.}
Full-refresh indices are zero-based.
Ratios denote selected tokens for RAS and retained
tokens after merging for BiGain.
Each configuration is shared by the host and its
DiCa variant.}
\label{tab:app_ras_bigain}
\begingroup
\footnotesize
\setlength{\tabcolsep}{3pt}
\renewcommand{\arraystretch}{1.16}
\begin{tabular}{@{}lllrrr@{}}
\toprule
Modality & Host & Full steps & A & B & C\\
\midrule
Image & RAS
& 0, 1, 21 & 25\% & 15\% & 10\%\\
Image & BiGain
& 0, 1, 21 & 45\% & 30\% & 25\%\\
Video & RAS
& 0, 1, 17 & 45\% & 25\% & 15\%\\
Video & BiGain
& 0, 1, 17 & 45\% & 25\% & 15\%\\
3D & RAS
& 0, 1, 20 & 45\% & 25\% & 10\%\\
\bottomrule
\end{tabular}
\endgroup
\end{table}

\subsection{Transfer across Editing Methods}
\label{app:transfer}

Table~\ref{tab:transfer} evaluates transfer to AnchorFlow
for native 3D editing and FlowAlign for video editing.
Each host and its DiCa variant use the same 100 tasks
within each editor.
AnchorFlow experiments use Hunyuan3D-2.1 with ToCa and DuCa.
We adapt FlowAlign to video editing using Wan2.1-1.3B,
generating 17 frames at 832 $\times$ 480 with 35 editing steps.
DiCa replaces token selection under matched refresh
budgets and preserves the editor's update rule.

\subsection{Metrics and Aggregation}

\paragraph{Comparison with uncached outputs.}
For an edited latent with $Q$ entries, latent MSE is
$\|z_N-z_N^{\mathrm{Dense}}\|_F^2/Q$.
PSNR and LPIPS compare decoded outputs against the matched
uncached result.
Native 3D comparisons use consistently rendered views
with the same camera and material settings.
The two-seed ablations average seeds within each task
and then average over tasks.

\paragraph{Semantic alignment and preservation.}
CLIP-T measures output-to-target-text similarity.
CLIP-E compares the output-minus-source image embedding
direction with the target-minus-source text embedding
direction.
DINO-T measures similarity to the uncached output,
and DINO-S measures similarity to the source.
The same feature extractor and preprocessing are used
within each comparison.

\paragraph{Efficiency and relative changes.}
Latency measures denoising, excluding model loading,
encoding, and decoding.
Speedup is dense latency divided by accelerated latency
under matched measurement settings.
Registered-operator FLOPs report the instrumented
operation counts per edit.
For a metric $m$, the relative change is
$100(m_{\mathrm{DiCa}}-m_{\mathrm{host}})/m_{\mathrm{host}}$.
Task-wise MSE win rate is the fraction of tasks with
lower latent MSE for DiCa.
Speedup in the budget sweep uses the ratio of mean
task latencies.
\section{Additional BiGain Results}
\label{app:bigain_results}

Table~\ref{tab:app_bigain} reports results at two compression
budgets for the BiGain adaptation.
DiCa determines which spatial blocks retain fine-grained
computation while preserving the host's full-refresh
schedule and requested token budget.
Across both budgets, DiCa improves latent MSE, PSNR,
and LPIPS for image and video editing.
Changes in semantic alignment and source similarity
vary across configurations.

\begin{table*}[t]
\centering
\caption{\textbf{BiGain under two compression budgets.}
Image experiments use FLUX.1-dev at 512 pixels with
42 editing steps; video experiments use Wan2.1-1.3B
at $832\times480$ with 17 frames and 35 editing steps.
BiGain$^\dagger$ denotes the ABM-inspired editing adaptation.
Each paired comparison uses the same full-refresh schedule
and requested compression budget.
Blue denotes DiCa; bold marks pairwise best values,
including ties at the reported precision.
Latency excludes encoding and decoding; FLOPs are per edit.}
\label{tab:app_bigain}
\begingroup
\scriptsize
\setlength{\tabcolsep}{3pt}
\renewcommand{\arraystretch}{1.14}
\resizebox{\textwidth}{!}{%
\begin{tabular}{@{}llrrrrrrrrrr@{}}
\toprule
\rowcolor{DiCaHead}
Method
& Budget
& Latency (s)$\downarrow$
& Speedup$\uparrow$
& TFLOPs$\downarrow$
& MSE$\downarrow$
& PSNR$\uparrow$
& LPIPS$\downarrow$
& CLIP-T$\uparrow$
& DINO-T$\uparrow$
& CLIP-E$\uparrow$
& DINO-S$\uparrow$\\
\midrule
\multicolumn{12}{@{}l}{\textit{Image (PIE-Bench)}}\\
Uncached
& --
& 26.219 & 1.00$\times$ & 1787.95
& - & - & -
& 0.26605 & 1 & 0.22558 & 0.65647\\
\midrule
BiGain$^\dagger$
& A
& 25.830 & 1.02$\times$ & 1337.62
& 0.11117 & 20.145 & 0.24219
& 0.24668 & 0.72215 & 0.05849 & \textbf{0.84759}\\
\rowcolor{DiCaSky}
\quad + DiCa
& A
& \textbf{23.060} & \textbf{1.14}$\times$ & \textbf{1337.38}
& \textbf{0.09439} & \textbf{21.230} & \textbf{0.20808}
& \textbf{0.26240} & \textbf{0.83113}
& \textbf{0.16159} & 0.76833\\
\midrule
BiGain$^\dagger$
& B
& 24.090 & 1.09$\times$ & 1214.85
& 0.13150 & 19.241 & 0.27531
& 0.23855 & 0.65748 & 0.01200 & \textbf{0.89231}\\
\rowcolor{DiCaSky}
\quad + DiCa
& B
& \textbf{21.310} & \textbf{1.23}$\times$ & \textbf{1214.59}
& \textbf{0.12849} & \textbf{19.319} & \textbf{0.27338}
& \textbf{0.24687} & \textbf{0.69631}
& \textbf{0.05011} & 0.87414\\
\midrule
\multicolumn{12}{@{}l}{\textit{Video (FiVE-Bench)}}\\
Uncached
& --
& 68.280 & 1.00$\times$ & 4381.42
& - & - & -
& 0.27560 & 1 & 0.11738 & 0.82407\\
\midrule
BiGain$^\dagger$
& A
& 34.940 & 1.95$\times$ & 1837.39
& 0.00617 & 28.943 & 0.04826
& 0.25414 & 0.86136 & 0.00833 & \textbf{0.93400}\\
\rowcolor{DiCaSky}
\quad + DiCa
& A
& \textbf{34.750} & \textbf{1.96}$\times$ & \textbf{1837.36}
& \textbf{0.00455} & \textbf{30.129} & \textbf{0.03955}
& \textbf{0.26107} & \textbf{0.89945}
& \textbf{0.05069} & 0.88896\\
\midrule
BiGain$^\dagger$
& B
& 24.330 & 2.81$\times$ & 1125.42
& 0.00667 & 28.771 & 0.04833
& 0.25351 & 0.85239 & 0.00420 & \textbf{0.93919}\\
\rowcolor{DiCaSky}
\quad + DiCa
& B
& \textbf{24.140} & \textbf{2.83}$\times$ & \textbf{1125.39}
& \textbf{0.00592} & \textbf{29.440} & \textbf{0.04426}
& \textbf{0.25417} & \textbf{0.86324}
& \textbf{0.00700} & 0.93100\\
\bottomrule
\end{tabular}%
}
\endgroup
\end{table*}

\section{Additional Analyses}
\label{app:diagnostics}

\subsection{Selection Stability under Shared Noise}
\label{app:noise_stability}

We evaluate 60 FLUX editing cases, with three frozen
states per case and four shared-noise draws per state.
The editing state, full-refresh anchor, timestep,
and conditions remain fixed.
Each noise draw constructs paired source and target
inputs, and each criterion selects $K$ positions.
For sets $S^{(a)}$ and $S^{(b)}$, retention is
\begin{equation}
R_{ab}=\frac{|S^{(a)}\cap S^{(b)}|}{K}.
\label{eq:noise_retention}
\end{equation}
We average over distinct draw pairs within each state,
then over states and tasks.
The BF16 and FP32 experiments evaluate selection
stability using displacement constructed from
branch-input subtraction.

\begin{table}[t]
\centering
\caption{\textbf{Selection stability under shared noise.}
Mean pairwise top-$K$ retention over 60 cases,
with three frozen states per case and four shared-noise
draws per state.
Budgets are fractions of the $M$ tokens.
Blue denotes DiCa in BF16.}
\label{tab:noise_stability}
\begingroup
\footnotesize
\setlength{\tabcolsep}{4pt}
\renewcommand{\arraystretch}{1.16}
\begin{tabular}{@{}lrr@{}}
\toprule
\rowcolor{DiCaHead}
Criterion & $K/M=10\%$ & $K/M=20\%$\\
\midrule
Source input norm & 37.96\% & 46.10\%\\
Target input norm & 39.10\% & 48.28\%\\
Source value norm & 36.50\% & 46.59\%\\
Target value norm & 38.76\% & 48.27\%\\
\rowcolor{DiCaSky}
DiCa (BF16) & 98.82\% & 98.80\%\\
FP32 control & 100.00\% & 100.00\%\\
\bottomrule
\end{tabular}
\endgroup
\end{table}

Table~\ref{tab:noise_stability} shows that DiCa retains
approximately 98.8\% of selected tokens in BF16,
compared with 36.5\%--48.3\% for single-branch criteria.
The FP32 control reaches 100\% at both budgets.

\subsection{Shared Selection and Displacement Scoring}
\label{app:shared_selection}

Table~\ref{tab:shared} evaluates DuCa and RAS on
20 image and 20 native 3D editing tasks with successful
dense edits.
Images use $512\times512$ resolution, and native 3D
uses 4096 latent tokens.
Results are averaged over two seeds per task and then
over tasks.
All variants use their host's fixed middle-budget
configuration.

Independent selects positions separately in each branch.
For DuCa, Shared uses common positions,
whereas Independent uses separate spatial random
selections for the two branches.
For RAS, Shared averages branch-specific native scores
before selecting a common token set.
DiCa replaces spatial selection with anchored net
displacement while preserving the host's computation,
schedule, and budget.

\subsection{Token-Selection Criteria}
\label{app:score_design}

Table~\ref{tab:ablation} compares six criteria on
20 video and 20 native 3D editing tasks,
with two seeds per task.
ToCa and RAS use their fixed middle-budget configurations.
All criteria share selected positions across branches.
Starvation weighting is disabled for all RAS variants.

Video experiments use 17 frames at $832\times480$,
35 editing steps, editing strength 0.7,
source and target guidance scales of 5,
and solver seeds 11 and 12.
Native 3D experiments use 4096 latent tokens and
40 editing steps.

\paragraph{Selection criteria.}
Random samples $K$ tokens without replacement using a
separate selection RNG seeded by $1009+1000k$ at step $k$.
Uniform selects flattened token indices
\begin{equation}
i_j=
\left\lfloor
\frac{(j+0.5)M}{K}
\right\rfloor,
\qquad j=0,\ldots,K-1,
\end{equation}
where $M$ is the number of selectable tokens.
This criterion is uniform over flattened indices.

Value norm uses the RMS magnitude of self-attention
value features cached at the latest full refresh,
averaged across branches, classifier-free guidance
copies, and layers.
Unanchored displacement uses the RMS displacement
from the initial state $z_0$.

Let
$\operatorname{RMS}(v)=\|v\|_2/\sqrt D$ for a token
with $D$ entries, and
$\Delta z_j=z_{j+1}-z_j$.
The displacement criteria are
\begin{align}
s_i^{\mathrm{Unanchored}}
&=\operatorname{RMS}\!\left(z_k(i)-z_0(i)\right),\\
s_i^{\mathrm{Path}}
&=\sum_{j=r}^{k-1}
\operatorname{RMS}\!\left(\Delta z_j(i)\right),\\
s_i^{\mathrm{Net}}
&=\operatorname{RMS}\!\left(z_k(i)-z_r(i)\right).
\end{align}
Here $r$ is the latest full-refresh step.
Path and Net include all state increments since $r$,
including reuse steps.
Path sums update magnitudes, whereas Net retains
cancellation between update directions.

\paragraph{Evaluation.}
MSE is measured in latent space.
PSNR and LPIPS use all 17 video frames or the same
six rendered views per shape, with matched uncached
references.
Results are averaged over two seeds within each task
and then equally over the 20 tasks.

\subsection{Cache Residual Analysis}
\label{app:cache_residual}

\paragraph{Experimental setting.}
This diagnostic uses a separate configuration from
the main evaluation.
We evaluate the first 60 image tasks in the frozen
efficiency-sweep manifest with ToCa and DuCa at refresh
periods 3, 6, and 10.
FLUX.1-dev runs in BF16 at a 512-pixel longest side,
with 20 scheduled steps, 17 active editing steps,
guidance 1.5/5.5, seed 11, and a 10\% partial-token budget.
Full refreshes occur at
$\{0,1,2,16\}\cup\{3+mp:m\ge0,\ 3+mp<16\}$
for period $p$.
DuCa also retains its aggressive-reuse steps.
The configurations provide paired partial-refresh
checkpoints.

\paragraph{Controlled execution.}
At each checkpoint, we freeze the state, anchor,
noise, conditions, RNG state, and cache history.
Every selector is evaluated after restoring this snapshot.
The controlled ToCa score combines the source branch's
first double-block value norm and age and applies a common
set across layers and branches.
DuCa uses the port's shared random mask.
This common-set execution corresponds to the set $S$
in the mixed-state decomposition.
Three random masks are recorded for each
checkpoint.

\paragraph{Field evaluation.}
For each set $S$, we evaluate the cached field
$A=\widehat G_{k,S}$, uncached current-state field
$B=G_k(z_k)$, and uncached mixed-state field
$C=G_k(\bar z_{k,S})$.
The mixed input uses the same noisy source and original
arithmetic order.
Errors are normalized by the square root of the number
of latent entries:
\begin{equation}
\epsilon=\frac{\|A-B\|_F}{\sqrt Q},\qquad
\eta=\frac{\|A-C\|_F}{\sqrt Q},\qquad
\delta=\frac{\|C-B\|_F}{\sqrt Q}.
\end{equation}
Their relationship is
\begin{equation}
\epsilon^2=\eta^2+\delta^2+
\frac{2\langle A-C,C-B\rangle}{Q}.
\label{eq:app_residual_identity}
\end{equation}
The cross term captures alignment between the residual
and mixed-state field difference.

\paragraph{Verification and aggregation.}
After probing, the original cache and field outputs
are restored for continuation.
At the checked checkpoint in each configuration,
repeated probes and reconstructed current-input
evaluations agree exactly.
On the first task, all configurations are replayed
without instrumentation and produce identical final
latents.
We verify Eq.~\eqref{eq:app_residual_identity} numerically.
Each configuration first averages errors over its
checkpoints.
We then compute relative changes and average them over
tasks and periods within each host.

\begin{table}[t]
\centering
\caption{\textbf{Controlled cache residual analysis.}
Relative error changes from the controlled host.
Each period averages 60 tasks. Mean weights tasks
and periods equally.}
\label{tab:app_residual}
\begingroup
\footnotesize
\setlength{\tabcolsep}{4pt}
\renewcommand{\arraystretch}{1.14}
\begin{tabular}{@{}llrrr@{}}
\toprule
Host & Period
& $\Delta\epsilon$ & $\Delta\eta$ & $\Delta\delta$\\
\midrule
ToCa & 3
& $-3.66\%$ & $-3.55\%$ & $-25.91\%$\\
ToCa & 6
& $-5.18\%$ & $-5.94\%$ & $-23.76\%$\\
ToCa & 10
& $-4.38\%$ & $-6.67\%$ & $-21.64\%$\\
ToCa & Mean
& $-4.41\%$ & $-5.39\%$ & $-23.77\%$\\
\midrule
DuCa & 3
& $-3.85\%$ & $-3.74\%$ & $-29.38\%$\\
DuCa & 6
& $-5.81\%$ & $-7.06\%$ & $-27.47\%$\\
DuCa & 10
& $-5.55\%$ & $-8.76\%$ & $-23.93\%$\\
DuCa & Mean
& $-5.07\%$ & $-6.52\%$ & $-26.93\%$\\
\bottomrule
\end{tabular}
\endgroup
\end{table}

\paragraph{Results.}
Table~\ref{tab:app_residual} shows mean residual reductions
of 5.39\%/6.52\% and update-error reductions of
4.41\%/5.07\% for ToCa/DuCa.
Within fixed checkpoints, omitted displacement and $\eta$
are positively associated (mean Spearman: 0.874/0.832).
Optimizing the displacement proxy also lowers mean $\eta$
at all three refresh periods.
\section{Refresh Visualization Details}
\label{app:visualizations}

\subsection{Image and Video Token Overlays}

Figure~\ref{fig:token_selection} contains four examples per
modality, arranged in separate image, video, and 3D rows.
Each example places the original host above its DiCa
variant, with three recorded steps shown from left to right.
Image tokens are mapped to spatial cells on source RGB
proxies. Video panels show a representative temporal
latent slice. Grids delineate token footprints, while
orange and blue cells mark recorded refreshed positions
for the host and its DiCa variant, respectively.
Each pair uses the same display mapping and crop.
Step indices are shown above the columns.

\subsection{Native 3D Surface Selection Maps}
We record 4,096 query anchors during source encoding and
capture target-branch selections at the first transformer
block, excluding the conditioning token.
Each host--DiCa pair starts from the same latent;
recording preserves outputs exactly.
At each mesh vertex, we compute the Gaussian-weighted
selected-anchor fraction over up to 32 nearest anchors
within $3\sigma$, using $\sigma=0.055$ after scaling the
longest bounding-box side to $1.9998$.
Unsupported vertices receive zero.
The field is interpolated over triangles with depth-based
occlusion. Paired panels share geometry, camera, lighting,
smoothing, a $[0,1]$ range, and display exponent $0.65$.
We show the first, middle, and last partial-refresh steps
from 40-step runs with seed 42.
ToCa/DuCa select 409 tokens; RAS selects 1,024.
Schedules and budgets match within each pair.
These separate visualization runs show smoothed selections
at initial anchors, not decoder sensitivity or precise
semantic edit regions.

\clearpage
\begin{figure*}[p]
\centering
\includegraphics[
  page=1,
  width=\textwidth,
  height=.90\textheight,
  keepaspectratio
]{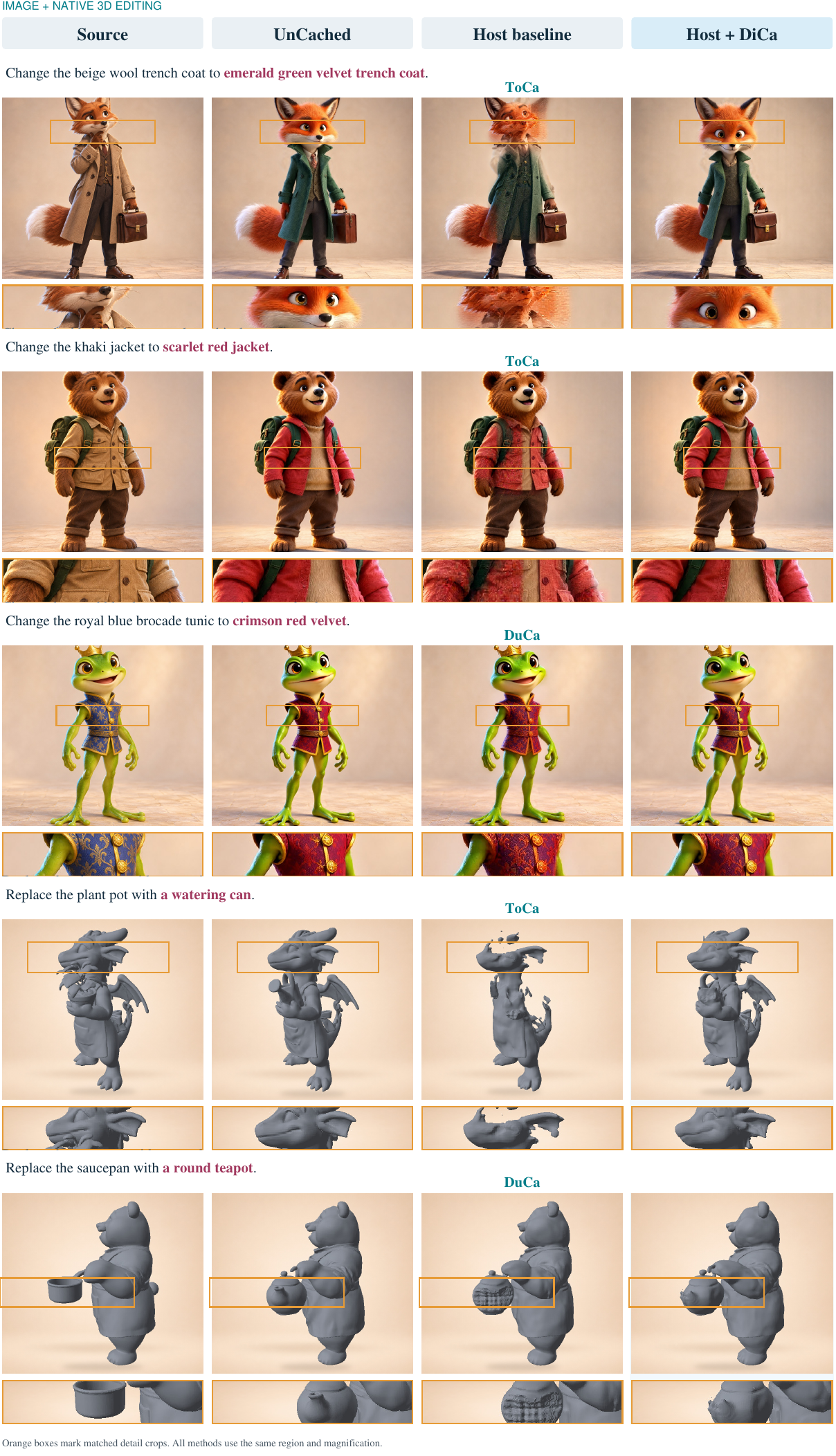}
\caption{\textbf{Additional qualitative comparisons.}
Each page presents three image and two native 3D editing
examples. From left to right, the columns show the source, the uncached reference, the host baseline, and the host with DiCa.
Orange boxes mark matching regions shown in the enlarged crops.}
\label{fig:app_additional_cases_a}
\end{figure*}
\clearpage

\begin{figure*}[p]
\centering
\includegraphics[
  page=2,
  width=\textwidth,
  height=.92\textheight,
  keepaspectratio
]{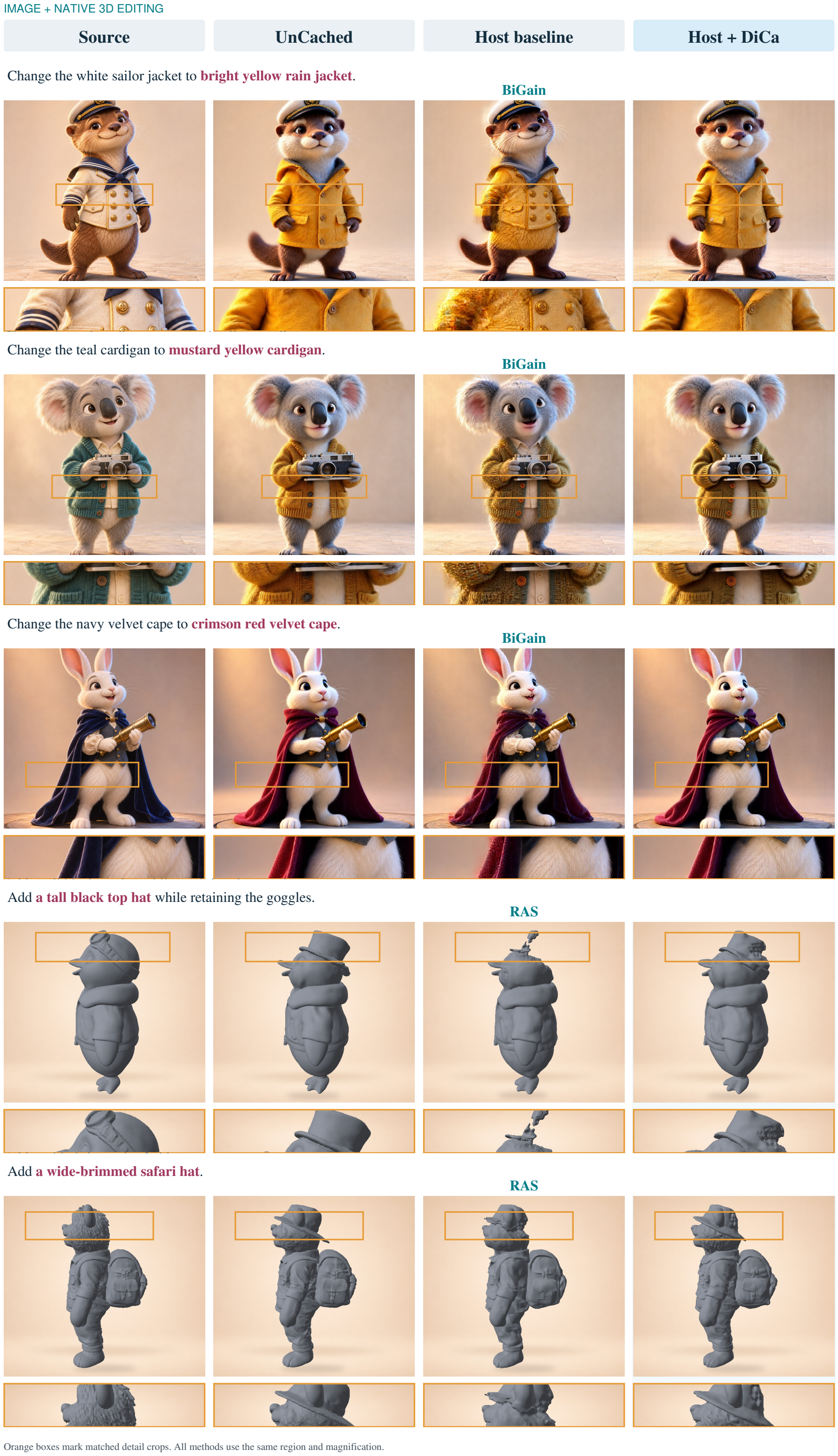}
\caption{\textbf{Additional qualitative comparisons (continued).}
Three further image and two native 3D editing examples,
using the same layout and visualization protocol.}
\label{fig:app_additional_cases_b}
\end{figure*}
\clearpage

\end{document}